\ifdefined\pdfminorversion\pdfminorversion=7\relax\fi
\documentclass[10pt,twocolumn,letterpaper]{article}

\usepackage[pagenumbers]{cvpr} %

\usepackage{graphicx}
\usepackage{multicol}
\usepackage{capt-of}

\usepackage{cuted} %

\usepackage{currfile} %

\usepackage{caption}
\usepackage{float} %
\usepackage{colortbl} %
\usepackage{multirow} %
\usepackage{tikz} %
\usetikzlibrary{arrows.meta,calc,fit,matrix,positioning,shapes.geometric}
\definecolor{rowgreen}{RGB}{239,247,235}
\definecolor{rowblue}{RGB}{232,241,251}
\definecolor{oursbg}{RGB}{252,242,219}
\newcolumntype{M}{>{\hspace{0.12em}}l<{\hspace{0.12em}}}
\newcolumntype{T}{>{\hspace{1.30em}}c<{\hspace{1.30em}}}
\newcolumntype{K}{>{\hspace{2.10em}}c<{\hspace{2.10em}}}
\newcolumntype{V}{>{\hspace{1.63em}}c<{\hspace{1.63em}}}
\newcolumntype{S}{>{\hspace{0.62em}}c<{\hspace{0.62em}}}
\newcolumntype{U}{>{\hspace{0.85em}}c<{\hspace{0.85em}}}
\newcolumntype{W}{>{\hspace{0.71em}}c<{\hspace{0.71em}}}

\definecolor{cvprblue}{rgb}{0.21,0.49,0.74}
\usepackage[pagebackref,breaklinks,colorlinks,allcolors=cvprblue]{hyperref}

\def\confName{CVPR}
\def\confYear{2027}

\title{VGGT-Confluence: Frame Sinks as Bridges for Consistent Long-Sequence 3D Reconstruction}

\author{%
    \raisebox{0.6em}[\height][\dimexpr\depth-\normalbaselineskip-0.1em\relax]{%
        \begin{tabular}[t]{@{}c@{}}
            Heyue Qian$^{1,\ast}$ \quad
            Jinhao You$^{2,\ast,\dagger}$ \quad
            Zhenze Wang$^{3}$ \quad
            Zhuohang Lyu$^{2}$ \quad
            Junwei Li$^{1,\dagger}$ \\[0.4em]
            $^{1}$Zhejiang University \qquad
            $^{2}$University of Pennsylvania \qquad
            $^{3}$Beihang University \\[0.1em]
            {\normalsize
            $^{\ast}$\,Equal contribution. \qquad
            $^{\dagger}$\,Corresponding authors.}
        \end{tabular}%
    }%
}

\makeatletter
\apptocmd{\@maketitle}{\begingroup
  \centering
  \includegraphics[width=\textwidth]{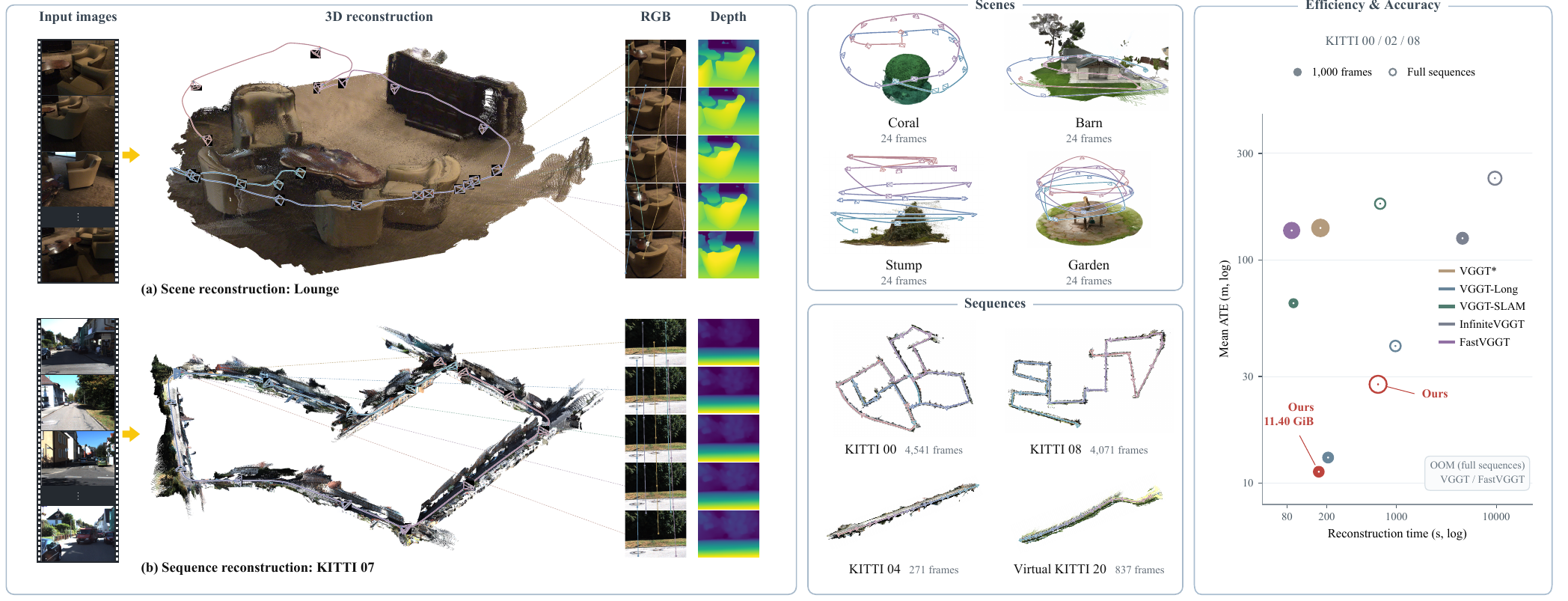}\par
  \captionsetup{type=figure,skip=5pt}
\caption{\textbf{Qualitative and quantitative comparison on long-context reconstruction.}
The left and center panels show representative reconstructions across scenes and sequences. The right panel compares trajectory accuracy and inference time; marker size encodes allocated GPU memory. Filled and hollow markers denote the 1,000-frame and full-sequence settings, respectively.}
  \label{fig:teaser}
  \vspace{8pt}
\endgroup
}{}{}
\makeatother

\begin{document}
\maketitle

\begin{abstract}
Feed-forward 3D reconstruction models such as Visual Geometry Grounded Transformer (VGGT) jointly estimate camera poses and scene geometry from multiple images. However, scaling these models to long sequences is hindered by costly dense cross-frame attention, long-range geometric inconsistencies, and scale drift. Our analysis of VGGT reveals frame sinks: reference-frame Camera and Register tokens receive particularly high cross-frame attention per token, with substantial variation across attention heads. Motivated by these observations, we introduce \textbf{VGGT-Confluence}, a training-free framework that uses these reference tokens to guide selective cross-window communication. For each window at each global attention layer, our method selects complementary support windows and adaptively controls each head's access to remote reference and Patch tokens. We further construct a hierarchy of reference reconstructions from sparsely sampled frames to constrain relative window scales over progressively longer temporal spans. Across indoor and driving benchmarks, VGGT-Confluence achieves state-of-the-art results on key long-sequence tracking and reconstruction metrics, including an average ATE RMSE of 15.891 m on KITTI Odometry and an ATE of 0.131 m with a Chamfer distance of 0.373 m on 1,000-frame ScanNet-50. On the first 1,000 frames of three KITTI sequences, it reduces runtime by 21.6\% relative to VGGT-Long and peak GPU memory by 66.2\% relative to VGGT$^*$. Code will be made publicly available.
\end{abstract}

\section{Introduction}
\label{sec:intro}

Reconstructing a coherent 3D scene from visual observations is
fundamental to robotics, autonomous driving, and spatial
perception~\cite{orbslam3_tro21,kitti_cvpr12,semanticfusion_icra17}. Recent feed-forward geometric models enable direct prediction of 3D structure from images.
DUSt3R~\cite{dust3r_cvpr24} formulates two-view reconstruction as
dense pointmap regression, while MASt3R~\cite{mast3r_eccv24}
incorporates feature matching into this framework. To handle more
views, CUT3R~\cite{cut3r_cvpr25} progressively integrates new
observations through a persistent state, whereas
Fast3R~\cite{fast3r_cvpr25} and VGGT~\cite{vggt_cvpr25} jointly
infer geometry from multiple views. VGGT alternates frame-wise and
global attention to predict camera parameters and dense scene
geometry within a unified network; VGGT-$\Omega$~\cite{vggtomega_cvpr26}
further improves reconstruction for both static and dynamic scenes.

Despite VGGT's strong multi-view geometric predictions, applying it
directly to long videos remains challenging \cite{fastvggt_iclr26,avggt_cvpr26,regimevggt_arxiv26}. As the number of input
frames grows, dense global attention incurs increasing computational
and memory costs. In addition, our analysis shows that longer contexts
can be accompanied by larger camera-pose and geometric errors in some
scenes (Supplementary Sec.~\ref{sec:supp-long-context-degradation}).
Existing approaches to handling long sequences broadly follow two directions. One line of work reduces the cost of cross-view interactions through
token compression or sparse attention~\cite{fastvggt_iclr26,sparsevggt_cvpr26,regimevggt_arxiv26}.
A second line of work divides a long sequence into overlapping local windows and
aligns their independently reconstructed
geometry~\cite{vggtlong_icra26,vggtslam_neurips25}. While windowing limits the cost of local interactions, independently inferred windows lack direct geometric context exchange during inference and can lead to inconsistent predictions. Local alignment alone may also leave the relative scales of distant windows insufficiently constrained.

This lack of communication raises a natural question: how can windows exchange useful geometric context without restoring dense global attention? To identify suitable representations, we examine VGGT's attention and observe that cross-frame attention preferentially
focuses on the reference frame, with its Camera and Register tokens
receiving particularly high attention per token
(Supplementary Sec.~\ref{sec:supp-routing}). We refer to this reference-centered concentration as a \emph{frame-level attention sink}, or \emph{frame sink}. This suggests that first frame
reference tokens may provide a compact interface for exchanging
window-level geometric context. We further observe substantial
variation in cross-frame attention across heads, consistent with
the head-specific patterns studied by HTTM~\cite{httm2026}. This observation motivates adaptive rather than uniform cross-window communication.

\begin{figure*}[t]
  \centering
  \includegraphics[width=\textwidth]{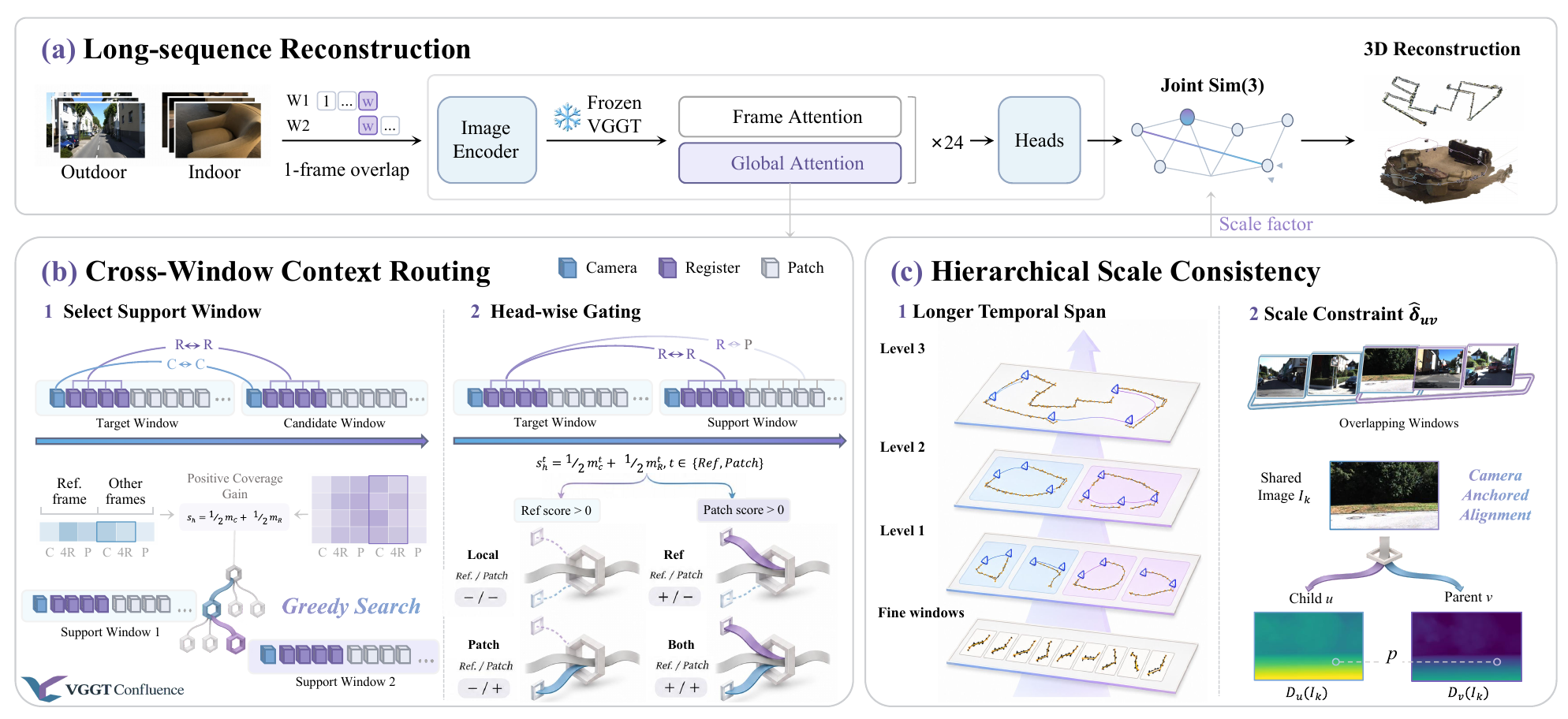}
    \caption{\textbf{Overview of VGGT-Confluence.}
    (a) A long sequence is organized into overlapping windows and processed by frozen VGGT with selective communication across windows. The resulting predictions are aligned
    through a joint Sim(3) graph.
    (b) Complementary support windows are selected to provide remote
    Patch information, while each attention head adaptively routes
    reference and Patch tokens.
    (c) A three-level hierarchy of sparse reference contexts provides scale
    constraints over progressively longer temporal spans.}
  \label{fig:method-overview}
\end{figure*}

Building on these observations, we propose
\textbf{VGGT-Confluence}, a training-free framework that combines dense local geometric modeling with selective cross-window context exchange during prediction, followed by hierarchical scale coordination after decoding (Fig.~\ref{fig:method-overview}). During geometric prediction, VGGT-Confluence preserves dense attention within overlapping windows while allowing reference Camera and Register queries to access their corresponding tokens across windows. At each global-attention layer, selected complementary support windows provide additional Patch information, while each attention head adaptively determines whether to receive
reference-token information, Patch information, both, or neither.

After decoding, the window-level reconstructions may still exhibit relative-scale discrepancies despite the preceding cross-window communication. To address these discrepancies, we further construct a hierarchy of sparse reference contexts that constrains their relative scales across progressively longer temporal spans. These constraints
are integrated into a Sim(3) alignment graph, forming a consistent
long-sequence reconstruction.

Experiments across driving sequences and indoor scenes demonstrate
the effectiveness of VGGT-Confluence for camera trajectory estimation
and dense reconstruction. Ablation studies further show how adaptive
cross-window communication and hierarchical scale coordination
contribute to its performance.

Our main contributions are threefold:
\begin{enumerate}
    \item We identify frame-level attention sinks in VGGT, where the reference frame's Camera and Register tokens receive particularly high attention per token from other frames, with patterns that vary across layers and heads.

    \item We develop a training-free mechanism that selects complementary support windows and adaptively routes remote reference and Patch information through individual attention heads, improving prediction consistency across windows while preserving the memory efficiency.

    \item We construct a hierarchy of sparse reference reconstructions and integrate their relative scale constraints into a Sim(3) alignment graph, coordinating window scales over progressively longer temporal spans to improve trajectory consistency.
\end{enumerate}

\section{Related Work}
\label{sec:related_work}

\subsection{Feed-Forward 3D Reconstruction}
Recent advances have extended 3D reconstruction from multi-stage geometric estimation and optimization~\cite{schoenberger_sfm_cvpr16,glomap2024,vggsfm_cvpr24} to feed-forward geometric prediction~\cite{dust3r_cvpr24,mast3r_eccv24,vggt_cvpr25,flare2025,pi3_2026}. DUSt3R~\cite{dust3r_cvpr24} directly regresses dense point maps from image pairs, while MASt3R~\cite{mast3r_eccv24} introduces learned descriptors to improve correspondence estimation. As these methods primarily operate on image pairs, multi-view reconstruction typically still requires integrating pairwise estimates into a common coordinate system~\cite{dust3r_cvpr24,mast3r_eccv24,mast3r_sfm}. In contrast, Fast3R~\cite{fast3r_cvpr25}, MUSt3R~\cite{must3r_cvpr25}, and MV-DUSt3R+~\cite{mvdust3r2025} extend this paradigm to joint multi-view inference, whereas VGGT~\cite{vggt_cvpr25} alternates frame-wise and global attention to jointly predict camera parameters, depth maps, point maps, and point tracks. Such global interactions allow geometric cues from different views to jointly inform camera prediction within the network. However, dense cross-view interactions become increasingly costly as sequences grow~\cite{flashvggt2026,avggt_cvpr26}, while maintaining pose and scale consistency over long sequences remains challenging~\cite{vggtlong_icra26,vggtslam_neurips25,longstream_arxiv26}.

\subsection{Scaling to Long Sequences}
To address these challenges, one line of work combines local reconstruction with global alignment, integrating predictions from local segments or submaps into a common coordinate system through registration or global optimization~\cite{vggtlong_icra26,slam3r_cvpr25,vggtslam_neurips25,mastre_slam_cvpr25}.
SLAM3R~\cite{slam3r_cvpr25} uses learned global registration, VGGT-Long~\cite{vggtlong_icra26} combines confidence-aware $\mathrm{Sim}(3)$ alignment with loop closure, and VGGT-SLAM~\cite{vggtslam_neurips25} optimizes on $\mathrm{SL}(4)$ to address projective ambiguities.
These methods primarily reconcile geometry after local inference.
Complementary approaches modify contextual interactions during prediction. Spann3R, CUT3R, and TTT3R retain historical context through spatial memory or continuously updated states~\cite{ttt3r2026,spann3r_3dv25,cut3r_cvpr25}; StreamVGGT and STream3R use causal attention and historical key-value (KV) caching~\cite{stream3r2026,streamvggt_iclr26}; and WinT3R~\cite{wint3r2026} couples sliding windows with a global Camera Token pool.
Scal3R~\cite{scal3r2026} shares sequence-level context through test-time updates to global memory and cross-chunk synchronization.
To reduce dense interaction costs, existing methods employ token merging~\cite{come2026,fastvggt_iclr26,litevggt_cvpr26,httm2026,regimevggt_arxiv26}, descriptor compression~\cite{flashvggt2026}, KV-cache compression~\cite{ovggt2026,stac2026,yuan2026infinitevggt}, or layer-wise attention adjustment with K/V subsampling~\cite{avggt_cvpr26,regimevggt_arxiv26}.

\subsection{Attention Biases and Special Tokens}
Transformer attention is unevenly distributed across tokens~\cite{vit_registers_iclr24,attentionsink2025,untrainedregisters2025,streamingllm_iclr24}, and attention heads exhibit heterogeneous contributions and redundancy~\cite{hess_cvpr26,efficientvit2023,sixteenheads2019,voita_acl19}.
StreamingLLM~\cite{streamingllm_iclr24} identifies attention sinks in language models, where initial tokens attract disproportionately high attention, while~\cite{vit_registers_iclr24} introduces register tokens for internal computation in vision Transformers.
VGGT~\cite{vggt_cvpr25} reconstructs scenes in the first camera's coordinate system and uses distinct learnable camera and register embeddings for the first and subsequent frames.
For long sequences, LongStream~\cite{longstream_arxiv26} examines first-frame attention bias in autoregressive visual geometry inference, STAC~\cite{stac2026} exploits spatio-temporal attention sparsity to retain important historical tokens, and VGGT-$\Omega$~\cite{vggtomega_cvpr26} aggregates cross-view information through a small set of register-like scene tokens.
However, exploiting frame-level attention sinks and distinct Camera and Register attention patterns to guide representation selection and head-wise routing for cross-window interactions in pretrained VGGT, thereby improving long-sequence pose consistency, remains underexplored.

\section{Method}
\label{sec:method}

VGGT-Confluence improves long-sequence consistency through two complementary stages (Fig.~\ref{fig:method-overview}). During prediction, it preserves dense intra-window attention with selective cross-window communication. After decoding, a hierarchy of sparse reference reconstructions provides long-range relative-scale constraints for joint Sim(3) alignment.

\subsection{Windowed Geometric Reconstruction}

Shorter contexts can yield more accurate reconstructions than
directly processing long sequences in some scenes. In our
analysis of 20 ScanNet scenes, extending the context from
50 to 500 frames raises the mean relative position and rotation
errors by approximately 25\% and 17\%, respectively, under
nested sampling with fixed evaluation frames
(Supplementary Sec.~\ref{sec:supp-long-context-degradation}).
We therefore organize a long sequence into overlapping short
windows, with one shared frame between consecutive windows
(Fig.~\ref{fig:method-overview}(a)).

The full sequence is provided as input, with dense attention
preserved within each window while direct cross-window
interactions are restricted. Predictions for the frame shared
by adjacent windows provide constraints for subsequent alignment,
but the overlap alone does not enable geometric context exchange
during prediction. We therefore introduce selective cross-window communication before the window predictions are decoded.

\subsection{Cross-Window Geometric Context}
\label{sec:method-context}

Different windows may observe complementary scene regions or provide additional views of shared content. To identify suitable representations for exchanging such context, we examine VGGT's cross-frame attention and observe that reference-frame Camera and Register tokens receive particularly high attention per token from other frames, a phenomenon we term a frame sink (Supplementary Sec.~\ref{sec:supp-routing}). We therefore use them as a compact communication interface: reference Camera queries attend to reference Camera keys in other windows, while reference Register queries attend to their remote counterparts.

We also introduce Patch information from selected support windows
to complement the local context. As shown in
Fig.~\ref{fig:scannet-context-case} in the supplementary material,
the effect of additional views varies across scenes and camera
motions. We therefore select support windows according to their
incremental response beyond the context already covered.

For target window $i$, let $a^C_{i,h}(j)$ denote the attention from
its reference Camera query to the reference Camera key of window $j$
in head $h$, and let $a^R_{i,h,r}(j)$ denote the attention from its
$r$-th reference Register query to the four reference Register keys
of window $j$, summed over those keys. Both responses use a joint
softmax over all local keys and the corresponding reference keys
from other windows.

Given the selected support set $\mathcal{S}_i$, let
$\mathcal{K}_i=\mathcal{S}_i\cup\{i\}$.
We define the gain of candidate window $j$ as
\begin{equation}
\begin{aligned}
g_i(j\mid\mathcal{S}_i)
&= \frac{1}{2H}\sum_{h=1}^{H}
\bigl[
a^C_{i,h}(j)
-\max_{k\in\mathcal{K}_i}a^C_{i,h}(k)
\bigr]_{+}\\
&+ \frac{1}{8H}\sum_{h,r}
\bigl[
a^R_{i,h,r}(j)
-\max_{k\in\mathcal{K}_i}a^R_{i,h,r}(k)
\bigr]_{+},
\end{aligned}
\label{eq:support-window-gain}
\end{equation}
where $\sum_{h,r}$ denotes summation over
$h=1,\ldots,H$ and $r=1,\ldots,4$,
$H$ is the number of attention heads, and
$[x]_{+}=\max(x,0)$.
Camera and Register responses receive equal total weight. The maximum over previously covered windows discounts redundant attention
responses, favoring candidates that offer additional head-specific
information.

Starting from an empty set, we greedily select the candidate with
the largest positive gain, up to two support windows per target.
This limit offers a practical accuracy--efficiency trade-off, as
shown in Fig.~\ref{fig:k-sweep-ate-time} in the supplementary
material. Figure~\ref{fig:cross-window-routing} visualizes the resulting
cross-window attention and selected Patch supports on KITTI07,
illustrating how reference-token and Patch communication
can involve different remote windows.

\begin{figure}[t]
  \centering
  \includegraphics[width=\linewidth]{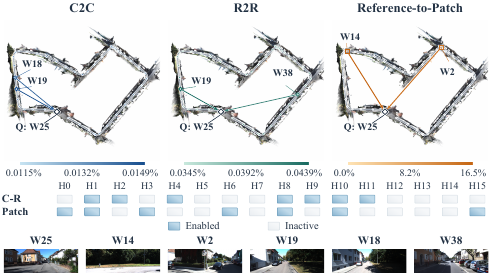}
  \caption{\textbf{Cross-window attention and head-wise routing on
  KITTI07.} For target window W25 at global-attention layer 12,
the Camera-to-Camera and Register-to-Register panels highlight the two sources with the largest attention mass, while the reference-to-Patch panel marks the selected support windows W14 and W2. Colors indicate attention mass with separate scales for each path. The head strip and images below show the head-wise routing modes and corresponding input views.}
  \label{fig:cross-window-routing}
\end{figure}

\subsection{Adaptive Head-Wise Routing}
\label{sec:adaptive-head-selection}

The preceding section identifies reference-token and Patch
information for cross-window communication, but attention heads do
not necessarily favor the same information. We further observe that cross-frame attention varies substantially across layers and heads (Supplementary Sec.~\ref{sec:supp-heterogeneity}). Therefore, we adaptively
select communication paths based on each head's response to remote
information, as illustrated in Fig.~\ref{fig:method-overview}(b).

For head $h$ in window $i$, let $d^t_{i,h}(q)$ and
$d^{t,\mathrm{local}}_{i,h}(q)$ denote the remote and local
responses of reference query $q$, where
$t\in\{\mathrm{ref},\mathrm{patch}\}$. We define the routing score
\begin{equation}
\begin{aligned}
s^t_{i,h}
={}&
\frac{1}{2}
\log\frac{d^t_{i,h}(c_i)}
{d^{t,\mathrm{local}}_{i,h}(c_i)}
+
\frac{1}{8}\sum_{r=1}^{4}
\log\frac{d^t_{i,h}(r_{i,r})}
{d^{t,\mathrm{local}}_{i,h}(r_{i,r})},
\end{aligned}
\label{eq:head-routing-score}
\end{equation}
where $c_i$ and $r_{i,r}$ are the reference Camera query and the
$r$-th reference Register query. The same Camera–Register weighting is retained as in support-window selection.

For reference tokens, the remote response is averaged over other
windows whereas the local response uses the current window. Each
Register response aggregates attention over the four reference Register keys of the corresponding window. For Patch tokens, responses are computed by averaging exponentiated attention logits over local or selected remote Patch keys.

A communication path is enabled only when its score is positive. Consequently, each head can use local attention alone, reference-token communication,
Patch communication, or both. If no support window is selected,
Patch communication is disabled. Routing is determined independently for each window and
global-attention layer. Reference queries attend jointly to local and
enabled remote keys, while all other queries remain window-local. Figure~\ref{fig:cross-window-routing}
shows an example of the resulting head-wise routing patterns. The
procedure introduces no trainable parameters.

\subsection{Hierarchical Scale Coordination}
\label{sec:hierarchical-scale-consistency}

\begin{figure}[t]
  \centering
  \includegraphics[width=\linewidth]{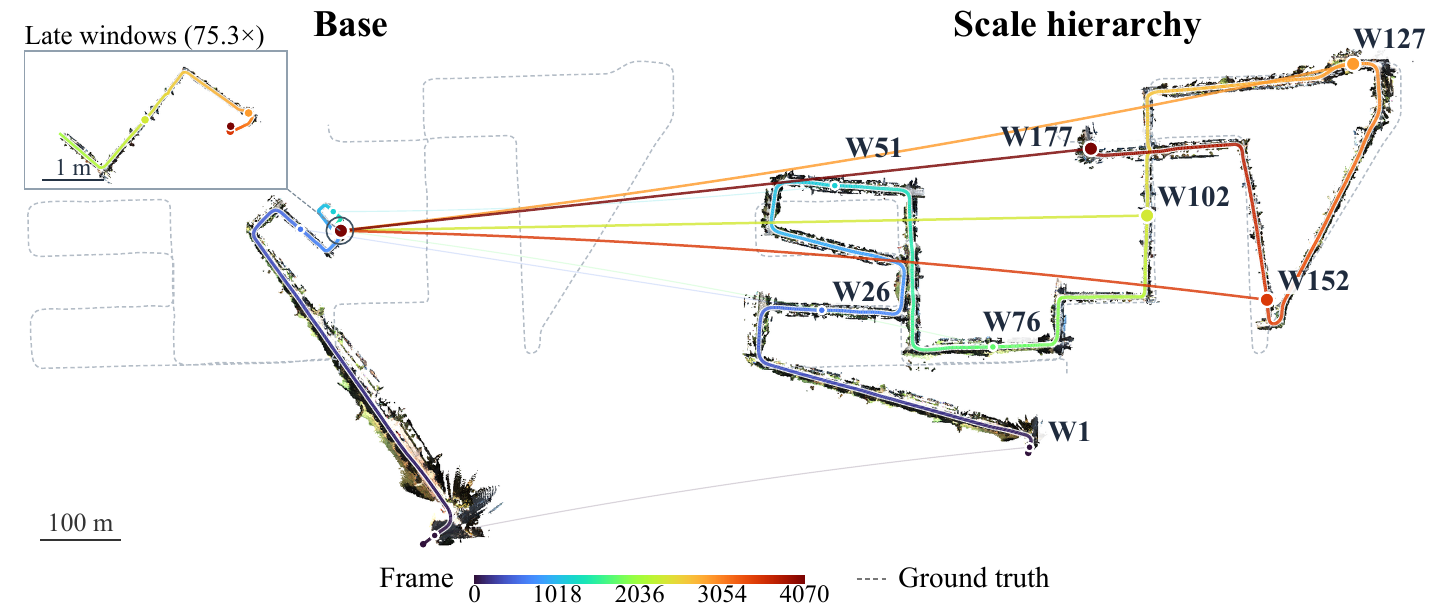}
  \caption{\textbf{Hierarchical scale coordination on KITTI08.}
  Base alignment (left) and the three-level scale hierarchy (right)
  use the same fine predictions and are independently aligned to
  ground truth with Sim(3). Both panels share the same view and
  scale. Colors indicate frame order, gray dashed curves show ground
  truth, and links connect corresponding windows. The inset
  magnifies the later part of the base reconstruction by
  $75.3\times$; scale bars are 100\,m in the main panels and 1\,m
  in the inset.}
  \label{fig:hierarchical-scale-consistency}
\end{figure}

Cross-window communication enriches local geometric predictions,
but scale differences may remain between windows. As shown in
Fig.~\ref{fig:hierarchical-scale-consistency}, base alignment
severely compresses the later part of KITTI08 trajectory, while hierarchical
scale constraints produce a more balanced trajectory using the
same local predictions. This observation suggests that local alignment
alone may not sufficiently constrain the relative scales of
distant sequence segments, motivating scale constraints over
longer temporal spans.

We construct three levels of sparse reference contexts, as
illustrated in Fig.~\ref{fig:method-overview}(c). At each level,
neighboring child nodes are grouped with up to five nodes per group
and a stride of four. At the first level, we collect the first,
middle, and last frames of each window, remove duplicates, and
jointly reconstruct them using frozen VGGT. At the second and third levels, we merge the sparse frames of their child contexts and
reconstruct them to form references over longer temporal spans. For each child–parent pair $(u,v)$, we estimate their relative
scale from predicted depths at corresponding pixels in shared
frames. After filtering low-confidence points, we aggregate valid
scale observations from the child's first, middle, and last frames
to obtain a relative log-scale observation
$\widehat{\delta}_{uv}$. The corresponding constraint is
\begin{equation}
  r_{uv}
  =
  \lambda_u-\lambda_v-\widehat{\delta}_{uv},
  \label{eq:hierarchical-scale-consistency}
\end{equation}
where $\lambda_u$ and $\lambda_v$ denote the log-scale variables of the child
and parent nodes, respectively.

We jointly optimize these hierarchical constraints with window
alignment and loop-closure constraints in a Sim(3) graph. Lower
levels coordinate neighboring windows, while higher levels connect
more distant sequence segments. The optimized transformations bring
the local predictions into a common coordinate frame.

\begin{table*}[t]
  \centering
  \caption{\textbf{Camera tracking on KITTI Odometry.}
    Results are reported as ATE RMSE in meters (lower is better).
    Orange shading marks the four lowest distinct values
    per column (darker is better; ties share the same shade).
    \textit{OOM} denotes out-of-memory.}
  \label{tab:kitti}

  \fontsize{5.8}{6.5}\selectfont
  \setlength{\tabcolsep}{6.8pt}
  \renewcommand{\arraystretch}{1.04}
  \setlength{\aboverulesep}{0.2ex}
  \setlength{\belowrulesep}{0.3ex}

  \definecolor{kittiorange1}{RGB}{252,242,231}
  \definecolor{kittiorange2}{RGB}{250,231,210}
  \definecolor{kittiorange3}{RGB}{247,217,186}
  \definecolor{kittiorange4}{RGB}{242,199,157}
  \definecolor{kittiorange5}{RGB}{235,177,126}

  \newcommand{\kitticell}[2]{\cellcolor{kittiorange#1}#2}

  \resizebox{\textwidth}{!}{%
  \begin{tabular}{@{}l|c|ccccccccccc@{}}
    \toprule[1pt]
    \multirow{2}{*}{Method}
      & \multirow{2}{*}{Mean ATE RMSE [m] $\downarrow$}
      & \multicolumn{11}{c}{Sequence ATE RMSE [m] $\downarrow$} \\
    \cmidrule(lr){3-13}
      & & 00 & 01 & 02 & 03 & 04 & 05 & 06
      & 07 & 08 & 09 & 10 \\
    \midrule

    CUT3R
      & 208.170
      & 190.374
      & 652.835
      & 298.676
      & 146.800
      & 22.894
      & 150.992
      & 133.894
      & 79.518
      & 225.908
      & 203.203
      & 184.780 \\

    Fast3R$^\dagger$
      & -- & N/A & N/A & N/A
      & 167.352 & 105.539
      & N/A & N/A & N/A & N/A & N/A & N/A \\

    VGGT
      & -- & \textit{OOM} & \textit{OOM} & \textit{OOM}
      & 25.307 & 6.878
      & \textit{OOM} & \textit{OOM} & \textit{OOM}
      & \textit{OOM} & \textit{OOM} & \textit{OOM} \\

    VGGT$^{*}$
      & -- & \textit{OOM}
      & 669.248
      & \textit{OOM}
      & 25.307
      & 6.878
      & 143.118
      & 39.947
      & 50.894
      & \textit{OOM}
      & 205.916
      & 192.634 \\

    VGGT-Omega
      & -- & \textit{OOM}
      & 355.162
      & \textit{OOM}
      & 13.791
      & \kitticell{5}{1.333}
      & \textit{OOM}
      & 8.526
      & 16.946
      & \textit{OOM} & \textit{OOM} & \textit{OOM} \\

    \midrule

    VGGT-SLAM
      & 110.346
      & 31.336
      & 225.914
      & 239.958
      & 53.750
      & 25.901
      & 64.340
      & 23.247
      & 64.758
      & 242.558
      & 159.942
      & 82.102 \\

    VGGT-Long
      & \kitticell{2}{27.816}
      & \kitticell{2}{10.807}
      & \kitticell{2}{65.911}
      & \kitticell{2}{55.024}
      & \kitticell{2}{5.529}
      & 3.938
      & \kitticell{2}{33.295}
      & \kitticell{2}{6.916}
      & \kitticell{2}{13.729}
      & \kitticell{2}{57.433}
      & \kitticell{2}{31.193}
      & \kitticell{2}{22.205} \\

    \midrule

    \textbf{Ours-W24}
      & \kitticell{5}{15.891}
      & \kitticell{4}{8.030}
      & \kitticell{4}{48.635}
      & \kitticell{5}{23.670}
      & \kitticell{5}{4.056}
      & \kitticell{3}{1.746}
      & \kitticell{3}{6.252}
      & \kitticell{4}{4.781}
      & \kitticell{5}{3.612}
      & \kitticell{5}{33.779}
      & \kitticell{3}{28.822}
      & \kitticell{3}{11.418} \\

    \textbf{Ours-W48}
      & \kitticell{4}{16.874}
      & \kitticell{5}{6.701}
      & \kitticell{5}{46.241}
      & \kitticell{4}{31.353}
      & \kitticell{3}{5.079}
      & \kitticell{2}{2.139}
      & \kitticell{4}{4.956}
      & \kitticell{5}{4.366}
      & \kitticell{4}{4.037}
      & \kitticell{4}{44.942}
      & \kitticell{4}{25.492}
      & \kitticell{5}{10.307} \\

    \textbf{Ours-W64}
      & \kitticell{3}{17.615}
      & \kitticell{3}{8.969}
      & \kitticell{3}{50.070}
      & \kitticell{3}{36.980}
      & \kitticell{4}{4.428}
      & \kitticell{4}{1.337}
      & \kitticell{5}{3.588}
      & \kitticell{3}{5.729}
      & \kitticell{3}{4.110}
      & \kitticell{3}{48.135}
      & \kitticell{5}{19.495}
      & \kitticell{4}{10.920} \\

    \bottomrule[1pt]
  \end{tabular}%
  }

  \par\vspace{1.5pt}
  {\raggedright\footnotesize
  $^\dagger$ N/A: Sequence length exceeds the 1,000-view image-index embedding capacity of the released Fast3R configuration used in our evaluation.\par}
\end{table*}

\begin{table*}[t]
  \centering
  \caption{\textbf{Camera tracking on Virtual KITTI.} Results are reported as ATE RMSE in meters (lower is better) across 30 independently evaluated scene--condition combinations. The last panel reports per-scene and overall averages. Light-green shading marks the four lowest distinct values in each column across all methods; darker shades indicate lower errors, and ties share the same shade.}
  \label{tab:virtual-kitti}

  \fontsize{5.8}{6.5}\selectfont
  \renewcommand{\arraystretch}{1.08}
  \setlength{\tabcolsep}{2.6pt}
  \definecolor{vkgreen3}{RGB}{231,246,229}
  \definecolor{vkgreen4}{RGB}{216,239,212}
  \definecolor{vkgreen5}{RGB}{195,229,188}
  \definecolor{vkgreen6}{RGB}{170,216,161}
  \newcommand{\vkg}[2]{\cellcolor{vkgreen#1}#2}

  \resizebox{\textwidth}{!}{%
  \begin{tabular}{@{}>{\hspace{0.12em}}l<{\hspace{0.12em}}|*{6}{c}|*{6}{c}|*{6}{c}@{}}
    \toprule[1pt]
    \multirow{2}{*}{Method}
      & \multicolumn{6}{c|}{Scene 01}
      & \multicolumn{6}{c|}{Scene 02}
      & \multicolumn{6}{c}{Scene 06} \\
    \cmidrule(lr){2-7} \cmidrule(lr){8-13} \cmidrule(lr){14-19}
      & Clone & Fog & Morning & Overcast & Rain & Sunset
      & Clone & Fog & Morning & Overcast & Rain & Sunset
      & Clone & Fog & Morning & Overcast & Rain & Sunset \\
    \midrule
    CUT3R
      & 48.065 & 61.663 & 53.917 & 40.364 & 50.296 & 45.827
      & 22.091 & 11.442 & 23.507 & 27.078 & 7.985 & 24.763
      & 0.576 & 0.466 & 0.662 & 0.802 & 0.999 & 1.023 \\

    Fast3R
      & 70.929 & 81.337 & 59.596 & 80.435 & 83.263 & 67.913
      & 33.508 & 28.958 & 31.705 & 33.854 & 28.463 & 33.792
      & 5.101 & 6.504 & 8.347 & 8.775 & 6.538 & 11.079 \\

    VGGT
      & 2.329 & 3.888 & 2.716 & 1.946 & 3.539 & 2.770
      & \vkg{3}{0.386} & 0.479 & 0.340 & 0.374 & 0.414 & 0.318
      & 0.171 & 0.186 & 0.141 & 0.144 & \vkg{3}{0.184} & 0.141 \\

    VGGT$^{*}$
      & 2.329 & 3.888 & 2.716 & 1.946 & 3.539 & 2.770
      & \vkg{3}{0.386} & 0.479 & 0.340 & 0.374 & 0.414 & 0.318
      & 0.171 & 0.186 & 0.141 & 0.144 & \vkg{3}{0.184} & 0.141 \\

    VGGT-Omega
      & 1.624 & 2.349 & \vkg{5}{1.273} & 1.557 & \vkg{5}{1.880} & \vkg{5}{1.538}
      & \vkg{6}{0.218} & \vkg{6}{0.170} & \vkg{5}{0.255} & \vkg{3}{0.305} & \vkg{5}{0.228} & 0.410
      & \vkg{5}{0.096} & \vkg{5}{0.126} & 0.129 & \vkg{3}{0.121} & \vkg{4}{0.172} & 0.131 \\

    VGGT-SLAM
      & 1.664 & 5.854 & \vkg{6}{1.154} & \vkg{3}{1.219} & 7.558 & \vkg{4}{1.732}
      & 0.587 & 0.274 & 0.716 & 0.440 & 0.348 & 0.477
      & 0.174 & 0.387 & \vkg{3}{0.119} & 0.160 & 0.290 & \vkg{3}{0.125} \\

    VGGT-Long
      & \vkg{5}{0.987} & \vkg{3}{1.846} & 1.879 & 1.617 & 2.229 & \vkg{6}{1.268}
      & 0.413 & 0.397 & 0.407 & 0.340 & 0.313 & \vkg{3}{0.317}
      & 0.146 & 0.340 & 0.146 & 0.172 & 0.360 & 0.166 \\
    \midrule
    \textbf{Ours-W24}
      & \vkg{3}{1.066} & \vkg{6}{0.609} & \vkg{3}{1.878} & \vkg{6}{0.443} & \vkg{6}{1.040} & 3.080
      & 0.391 & \vkg{3}{0.270} & \vkg{6}{0.252} & \vkg{5}{0.210} & \vkg{4}{0.250} & \vkg{6}{0.212}
      & \vkg{4}{0.097} & \vkg{6}{0.071} & \vkg{6}{0.066} & \vkg{6}{0.064} & 0.224 & \vkg{4}{0.098} \\

    \textbf{Ours-W48}
      & \vkg{4}{1.006} & \vkg{5}{0.877} & 2.522 & \vkg{4}{0.906} & \vkg{4}{2.001} & \vkg{3}{1.799}
      & \vkg{4}{0.370} & \vkg{5}{0.224} & \vkg{3}{0.311} & \vkg{4}{0.269} & \vkg{6}{0.226} & \vkg{4}{0.249}
      & \vkg{6}{0.094} & \vkg{4}{0.127} & \vkg{4}{0.083} & \vkg{5}{0.083} & \vkg{6}{0.115} & \vkg{6}{0.062} \\

    \textbf{Ours-W64}
      & \vkg{6}{0.976} & \vkg{4}{1.124} & \vkg{4}{1.813} & \vkg{5}{0.804} & \vkg{3}{2.054} & 1.870
      & \vkg{5}{0.357} & \vkg{4}{0.241} & \vkg{4}{0.306} & \vkg{6}{0.194} & \vkg{3}{0.300} & \vkg{5}{0.239}
      & \vkg{3}{0.124} & \vkg{3}{0.154} & \vkg{5}{0.080} & \vkg{4}{0.110} & \vkg{5}{0.151} & \vkg{5}{0.096} \\
    \bottomrule[1pt]
  \end{tabular}}

  \vspace{0.65em}

  \resizebox{\textwidth}{!}{%
  \begin{tabular}{@{}>{\hspace{0.12em}}l<{\hspace{0.12em}}|*{6}{c}|*{6}{c}|*{6}{c}@{}}
    \toprule[1pt]
    \multirow{2}{*}{Method}
      & \multicolumn{6}{c|}{Scene 18}
      & \multicolumn{6}{c|}{Scene 20}
      & \multicolumn{6}{c}{Average} \\
    \cmidrule(lr){2-7} \cmidrule(lr){8-13} \cmidrule(lr){14-19}
      & Clone & Fog & Morning & Overcast & Rain & Sunset
      & Clone & Fog & Morning & Overcast & Rain & Sunset
      & 01 Avg. & 02 Avg. & 06 Avg. & 18 Avg. & 20 Avg. & All Avg. \\
    \midrule
    CUT3R
      & 9.019 & 11.293 & 6.361 & 20.315 & 13.967 & 40.895
      & 128.238 & 72.293 & 119.288 & 113.752 & 73.152 & 110.728
      & 50.022 & 19.478 & 0.755 & 16.975 & 102.908 & 38.028 \\

    Fast3R
      & 70.858 & 61.166 & 63.259 & 68.182 & 64.503 & 62.659
      & 171.268 & 215.362 & 205.062 & 182.145 & 224.982 & 180.963
      & 73.912 & 31.714 & 7.724 & 65.105 & 196.630 & 75.017 \\

    VGGT
      & 2.567 & 1.625 & 2.125 & 2.539 & 1.884 & 2.068
      & 38.712 & 39.641 & 39.934 & 34.886 & 30.936 & 33.403
      & 2.865 & 0.385 & 0.161 & 2.135 & 36.252 & 8.360 \\

    VGGT$^{*}$
      & 2.567 & 1.625 & 2.125 & 2.539 & 1.884 & 2.068
      & 38.712 & 39.641 & 39.934 & 34.886 & 30.936 & 33.403
      & 2.865 & 0.385 & 0.161 & 2.135 & 36.252 & 8.360 \\

    VGGT-Omega
      & 1.660 & 2.211 & 1.310 & \vkg{5}{1.168} & \vkg{4}{1.710} & \vkg{4}{1.441}
      & \vkg{5}{3.816} & 8.763 & \vkg{6}{3.061} & \vkg{3}{4.273} & 6.434 & \vkg{3}{4.243}
      & 1.704 & \vkg{5}{0.264} & \vkg{3}{0.129} & 1.583 & \vkg{3}{5.098} & \vkg{3}{1.756} \\

    VGGT-SLAM
      & 3.373 & 2.267 & 3.342 & 3.870 & 4.939 & 5.152
      & 8.605 & \vkg{3}{7.401} & 7.208 & \vkg{6}{2.736} & 8.577 & 9.615
      & 3.197 & 0.474 & 0.209 & 3.824 & 7.357 & 3.012 \\

    VGGT-Long
      & \vkg{4}{1.592} & \vkg{3}{1.209} & \vkg{3}{1.150} & \vkg{3}{1.297} & \vkg{5}{1.286} & 1.832
      & 8.810 & 10.073 & 5.150 & \vkg{4}{3.484} & \vkg{5}{4.161} & \vkg{5}{3.603}
      & \vkg{3}{1.638} & 0.365 & 0.222 & \vkg{3}{1.394} & 5.880 & 1.900 \\
    \midrule
    \textbf{Ours-W24}
      & \vkg{5}{1.489} & \vkg{6}{0.483} & \vkg{4}{0.778} & \vkg{4}{1.251} & \vkg{3}{1.766} & \vkg{3}{1.580}
      & \vkg{6}{3.217} & \vkg{6}{3.853} & \vkg{4}{4.301} & \vkg{5}{3.363} & \vkg{6}{3.468} & \vkg{6}{2.419}
      & \vkg{6}{1.353} & \vkg{6}{0.264} & \vkg{5}{0.103} & \vkg{4}{1.225} & \vkg{6}{3.437} & \vkg{6}{1.276} \\

    \textbf{Ours-W48}
      & \vkg{6}{1.050} & \vkg{4}{1.090} & \vkg{6}{0.499} & 1.303 & 2.050 & \vkg{5}{1.122}
      & \vkg{3}{5.550} & \vkg{5}{4.311} & \vkg{5}{4.243} & 5.217 & \vkg{4}{5.078} & 5.210
      & \vkg{4}{1.519} & \vkg{3}{0.275} & \vkg{6}{0.094} & \vkg{5}{1.186} & \vkg{4}{4.935} & \vkg{4}{1.602} \\

    \textbf{Ours-W64}
      & \vkg{3}{1.619} & \vkg{5}{0.868} & \vkg{5}{0.558} & \vkg{6}{0.521} & \vkg{6}{1.143} & \vkg{6}{1.004}
      & \vkg{4}{5.167} & \vkg{4}{4.405} & \vkg{3}{4.432} & 5.346 & \vkg{3}{5.565} & \vkg{4}{3.636}
      & \vkg{5}{1.440} & \vkg{4}{0.273} & \vkg{4}{0.119} & \vkg{6}{0.952} & \vkg{5}{4.759} & \vkg{5}{1.509} \\
    \bottomrule[1pt]
  \end{tabular}}
\end{table*}

\section{Experiments}
\label{sec:experiment}

\subsection{Experimental Setup}

\paragraph{Datasets and metrics.}
We evaluate camera pose estimation and dense reconstruction on real and synthetic driving sequences and indoor scenes, using only RGB images as input. We use all 11
labeled KITTI Odometry sequences (00--10)~\cite{kitti_cvpr12} and
five Virtual KITTI scenes under six visual conditions
~\cite{virtualkitti_cvpr16}. For both driving benchmarks, we report
ATE RMSE after sequence-level Sim(3) alignment.

On ScanNet-50~\cite{scannet_cvpr17}, we evaluate 100, 300, 500, and
1,000 input frames, reporting ATE, ARE, translational and rotational
RPE, and Chamfer distance using our FastVGGT-based evaluation
pipeline~\cite{fastvggt_iclr26}. Additional evaluations on two RGB-D datasets,
7-Scenes~\cite{7scenes_cvpr13} and NRGBD~\cite{neuralrgbd_cvpr22},
at frame strides of 3 and 10 are provided in the supplementary
material. Component ablations additionally include Mip-NeRF 360~\cite{barron2022mipnerf360} to cover subject-centered camera motion.

\paragraph{Implementation and baselines.}
VGGT-Confluence uses frozen pretrained VGGT
weights. We evaluate local window lengths $W\in\{24,48,64\}$
with one shared frame between adjacent windows. $W=24$ matches the upper end of VGGT's training frame count,
while $W=48$ and $W=64$ test larger local contexts.
Each window selects at most two support windows per global-attention
layer, with adaptive head-wise routing and three levels of hierarchical
scale coordination. We use the released implementations of the
comparison methods. VGGT$^{*}$ denotes the memory-efficient VGGT
implementation described by FastVGGT, which executes all 24 Transformer blocks
while retaining only the intermediate features from layers 4, 11, 17, and 23 required by the
prediction heads~\cite{fastvggt_iclr26}. All experiments are conducted on a single
NVIDIA H20 GPU.

\begin{table*}[t]
  \centering
  \caption{\textbf{Quantitative results on ScanNet-50.} Each frame group reports
  ATE (m), ARE ($^\circ$), translational RPE (m), rotational RPE
  ($^\circ$), and Chamfer distance (m); lower is better. Blue shading
  marks the four lowest distinct displayed values for each metric and
  frame budget. Darker cells indicate lower values, and ties share the
  same shade.}
  \label{tab:scannet}

  \fontsize{5.5}{6.2}\selectfont
  \setlength{\tabcolsep}{1.2pt}
  \renewcommand{\arraystretch}{1.08}

  \definecolor{scannetblue1}{RGB}{235,243,249}
  \definecolor{scannetblue2}{RGB}{219,233,245}
  \definecolor{scannetblue3}{RGB}{199,220,239}
  \definecolor{scannetblue4}{RGB}{174,204,230}
  \definecolor{scannetblue5}{RGB}{145,182,216}

  \newcommand{\scannercell}[2]{\cellcolor{scannetblue#1}#2}

  \resizebox{\textwidth}{!}{%
  \begin{tabular}{@{}l|ccccc|ccccc|ccccc|ccccc@{}}
    \toprule[1pt]
    \multirow{2}{*}{Method}
      & \multicolumn{5}{c|}{\textbf{1000 frames}}
      & \multicolumn{5}{c|}{\textbf{500 frames}}
      & \multicolumn{5}{c|}{\textbf{300 frames}}
      & \multicolumn{5}{c}{\textbf{100 frames}} \\
    \cmidrule(lr){2-6}
    \cmidrule(lr){7-11}
    \cmidrule(lr){12-16}
    \cmidrule(lr){17-21}
      & ATE $\scriptstyle\downarrow$
      & ARE $\scriptstyle\downarrow$
      & RPE-t $\scriptstyle\downarrow$
      & RPE-r $\scriptstyle\downarrow$
      & Chamfer $\scriptstyle\downarrow$
      & ATE $\scriptstyle\downarrow$
      & ARE $\scriptstyle\downarrow$
      & RPE-t $\scriptstyle\downarrow$
      & RPE-r $\scriptstyle\downarrow$
      & Chamfer $\scriptstyle\downarrow$
      & ATE $\scriptstyle\downarrow$
      & ARE $\scriptstyle\downarrow$
      & RPE-t $\scriptstyle\downarrow$
      & RPE-r $\scriptstyle\downarrow$
      & Chamfer $\scriptstyle\downarrow$
      & ATE $\scriptstyle\downarrow$
      & ARE $\scriptstyle\downarrow$
      & RPE-t $\scriptstyle\downarrow$
      & RPE-r $\scriptstyle\downarrow$
      & Chamfer $\scriptstyle\downarrow$ \\
    \midrule

    CUT3R
      & 1.187 & 60.846 & 0.042 & 0.992 & 0.586
      & 0.956 & 31.038 & 0.057 & 1.395 & 0.570
      & 0.734 & 16.066 & 0.078 & 1.591 & 0.543
      & 0.288 & 6.316 & 0.099 & 1.910 & 0.457 \\

    Fast3R
      & \textit{OOM} & \textit{OOM} & \textit{OOM}
      & \textit{OOM} & \textit{OOM}
      & 0.926 & 33.595 & 0.438 & 24.183 & 0.545
      & 0.870 & 29.955 & 0.406 & 21.956 & 0.520
      & 0.789 & 25.278 & 0.423 & 20.500 & 0.513 \\

    VGGT
      & \textit{OOM} & \textit{OOM} & \textit{OOM}
      & \textit{OOM} & \textit{OOM}
      & \textit{OOM} & \textit{OOM} & \textit{OOM}
      & \textit{OOM} & \textit{OOM}
      & \scannercell{2}{0.146} & \scannercell{5}{3.657}
      & 0.039 & 0.757 & 0.451
      & \scannercell{4}{0.140} & \scannercell{5}{3.575}
      & 0.056 & 1.175 & 0.441 \\

    VGGT$^{*}$
      & 0.193 & 4.822 & \scannercell{2}{0.039} & 1.007 & 0.463
      & 0.176 & 4.134 & 0.041 & 0.947 & 0.464
      & \scannercell{2}{0.146} & \scannercell{5}{3.657}
      & 0.039 & 0.757 & 0.451
      & \scannercell{4}{0.140} & \scannercell{5}{3.575}
      & 0.056 & 1.175 & 0.441 \\

    VGGT-Omega
      & \scannercell{2}{0.144} & \scannercell{2}{3.626}
      & \scannercell{3}{0.021} & 0.482 & 0.540
      & \scannercell{2}{0.150} & \scannercell{2}{3.737}
      & 0.026 & 0.559 & 0.553
      & \scannercell{3}{0.141} & \scannercell{3}{3.671}
      & 0.029 & 0.648 & 0.552
      & \scannercell{5}{0.137} & \scannercell{4}{3.587}
      & \scannercell{5}{0.048} & \scannercell{4}{1.103} & 0.545 \\

    VGGT-SLAM
      & 0.146 & 3.912
      & \scannercell{5}{0.012} & \scannercell{2}{0.296}
      & \scannercell{2}{0.384}
      & \scannercell{3}{0.144} & 3.790
      & \scannercell{5}{0.016} & \scannercell{4}{0.400}
      & \scannercell{4}{0.370}
      & \scannercell{4}{0.137} & 3.773
      & \scannercell{5}{0.022} & \scannercell{4}{0.526}
      & \scannercell{3}{0.387}
      & 0.147 & 3.839
      & \scannercell{4}{0.049} & \scannercell{5}{1.097}
      & \scannercell{2}{0.363} \\

    VGGT-Long
      & 0.185 & 4.371
      & \scannercell{4}{0.017} & 0.368
      & 0.393
      & 0.162 & 4.126
      & \scannercell{2}{0.020} & 0.452
      & \scannercell{5}{0.366}
      & 0.153 & 3.846
      & \scannercell{3}{0.026} & \scannercell{2}{0.563}
      & \scannercell{5}{0.372}
      & 0.153 & \scannercell{3}{3.772}
      & \scannercell{3}{0.054} & \scannercell{3}{1.141}
      & \scannercell{4}{0.359} \\

    \midrule

    \textbf{Ours-W24}
      & \scannercell{3}{0.138} & \scannercell{3}{3.624}
      & \scannercell{5}{0.012} & \scannercell{5}{0.291}
      & \scannercell{3}{0.382}
      & \scannercell{3}{0.144} & \scannercell{4}{3.650}
      & \scannercell{5}{0.016} & \scannercell{5}{0.392}
      & \scannercell{2}{0.375}
      & \scannercell{5}{0.136} & \scannercell{4}{3.661}
      & \scannercell{5}{0.022} & \scannercell{5}{0.518}
      & 0.397
      & \scannercell{2}{0.146} & 3.843
      & \scannercell{2}{0.055} & 1.266
      & \scannercell{5}{0.356} \\

    \textbf{Ours-W48}
      & \scannercell{5}{0.131} & \scannercell{5}{3.584}
      & \scannercell{5}{0.012} & \scannercell{4}{0.292}
      & \scannercell{5}{0.373}
      & \scannercell{5}{0.141} & \scannercell{5}{3.611}
      & \scannercell{4}{0.017} & \scannercell{3}{0.404}
      & \scannercell{3}{0.371}
      & \scannercell{3}{0.141} & \scannercell{2}{3.720}
      & \scannercell{4}{0.024} & \scannercell{3}{0.550}
      & \scannercell{4}{0.380}
      & \scannercell{3}{0.145} & \scannercell{2}{3.780}
      & 0.057 & 1.181
      & \scannercell{3}{0.361} \\

    \textbf{Ours-W64}
      & \scannercell{4}{0.133} & \scannercell{4}{3.608}
      & \scannercell{5}{0.012} & \scannercell{3}{0.294}
      & \scannercell{4}{0.374}
      & \scannercell{4}{0.142} & \scannercell{3}{3.659}
      & \scannercell{3}{0.018} & \scannercell{2}{0.413}
      & 0.384
      & 0.157 & 3.807
      & \scannercell{2}{0.028} & 0.610
      & \scannercell{2}{0.395}
      & 0.148 & 3.832
      & \scannercell{2}{0.055} & \scannercell{2}{1.167}
      & 0.376 \\

    \bottomrule[1pt]
  \end{tabular}%
  }
\end{table*}

\subsection{Results}

\paragraph{Driving sequences.}
VGGT-Confluence improves trajectory accuracy across real and
synthetic driving benchmarks. On KITTI Odometry (Table~\ref{tab:kitti}),
Ours-W24 achieves a mean ATE of 15.891\,m, a 42.9\% reduction relative to VGGT-Long. Across the three window configurations, our method achieves the lowest ATE among all compared methods on 10 of the 11 sequences. On Virtual KITTI (Table~\ref{tab:virtual-kitti}), Ours-W24 achieves a
mean ATE of 1.276\,m, reducing the error by 32.8\% and 27.3\%
relative to VGGT-Long and VGGT-$\Omega$, respectively.
It also outperforms VGGT-Long in 27 of the 30 cases, including all fog and overcast cases, demonstrating robust tracking improvements across diverse weather and lighting conditions. Among the tested window lengths, Ours-W24 achieves the lowest
mean ATE on both benchmarks, while larger windows perform better in some cases. This suggests that the effect
of increasing local context on trajectory accuracy is
sequence-dependent.

\paragraph{Indoor sequences.}

On ScanNet-50 (Table~\ref{tab:scannet}), VGGT-Confluence shows increasingly pronounced improvements in camera tracking as the input length grows. For Ours-W48, the relative ATE
reduction over VGGT-Long increases from 5.2\% at 100 frames to 29.2\% at
1,000 frames. In particular, at 1,000 frames, it achieves the lowest ATE of 0.131\,m, ARE of $3.584^\circ$, and Chamfer distance of 0.373\,m among the compared methods, demonstrating improvements in both pose estimation and dense reconstruction. At 300 and 500 frames, however, VGGT-Long retains slightly lower Chamfer distances, by 0.008\,m and 0.005\,m, respectively, indicating that geometric improvements are not uniform across input lengths.

Additional evaluations (Supplementary Sec.~\ref{sec:supp-rgbd-results}) show improved completeness and normal consistency across all three window configurations on 7-Scenes, while Ours-W64 improves all mean reconstruction metrics over VGGT-Long on NRGBD at both sampling strides.

\begin{figure}[t]
  \centering
  \includegraphics[width=0.9\linewidth]{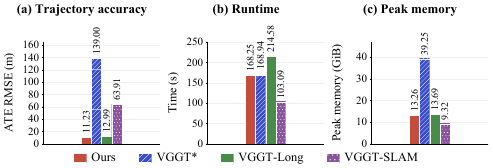}
  \caption{\textbf{Accuracy, runtime, and memory comparison on KITTI Odometry.}
  Average (a) trajectory ATE RMSE, (b) runtime, and (c) peak GPU
  memory over the first 1,000 frames of sequences 00,
  02, and 08. Lower is better for all metrics.}
  \label{fig:accuracy-runtime-memory}
\end{figure}

\paragraph{Runtime and memory.}
We evaluate runtime and peak GPU memory on the first 1,000 frames
of KITTI Odometry sequences 00, 02, and 08 (Fig.~\ref{fig:accuracy-runtime-memory}).
Compared with VGGT-Long, VGGT-Confluence achieves lower mean ATE
(11.230 vs. 12.992\,m) while reducing runtime by 21.6\%,
with comparable peak memory (13.263 vs. 13.690\,GiB).
Relative to VGGT$^{*}$, it reduces peak memory by 66.2\%
at nearly identical runtime while achieving substantially lower trajectory error.
Although VGGT-SLAM is faster and uses less memory,
its mean ATE is considerably higher.
These results demonstrate a favorable accuracy–efficiency balance for long-sequence reconstruction.

\begin{figure*}[t]
    \centering
    \includegraphics[width=0.96\textwidth]{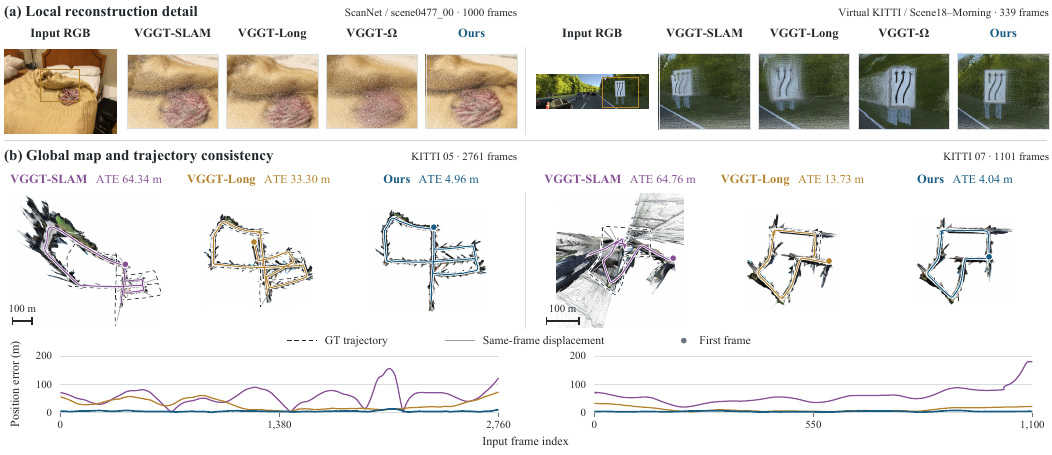}
    \caption{\textbf{Qualitative comparison of local reconstruction
    detail and global consistency.}
    (a) Local reconstruction details on ScanNet
    scene0477\_00 (1,000 frames) and Virtual KITTI
    Scene 18--Morning (339 frames).
    (b) Accumulated point-cloud maps on KITTI~05
    (2,761 frames) and KITTI~07 (1,101 frames),
    with per-frame position errors shown below.
    Dashed lines denote ground-truth trajectories,
    thin segments indicate same-frame displacements,
    and dots mark the first frame.}
    \label{fig:qual_comparison}
\end{figure*}

\paragraph{Qualitative comparison.}
Fig.~\ref{fig:qual_comparison} presents qualitative comparisons
of local reconstruction detail and global map and trajectory
consistency. On ScanNet and Virtual KITTI, VGGT-Confluence
retains clearer fabric patterns and road-sign markings than
VGGT-SLAM and VGGT-Long (Fig.~\ref{fig:qual_comparison}(a)).
On the full KITTI~05 and 07 sequences, its accumulated maps
better preserve the overall road layouts, with lower per-frame
position errors (Fig.~\ref{fig:qual_comparison}(b)).
Additional qualitative results are provided in supplementary material.

\subsection{Ablation Study}
\label{sec:ablation}

\paragraph{Component ablation.}
We ablate cross-window communication and hierarchical scale
coordination across continuous driving, multi-directional indoor
motion, and subject-centered capture. Table~\ref{tab:component-ablation}
reports results on 11 KITTI Odometry sequences, 12 conditions from
two Virtual KITTI scenes, 10 ScanNet scenes, and 5 Mip-NeRF 360
scenes, with two components independently enabled or disabled.

On KITTI Odometry, communication alone reduces ATE from 47.086\,m to
43.153\,m, while scale coordination alone yields a larger reduction to 19.051\,m.
Combining both components further reduces ATE to 16.874\,m. On
Virtual KITTI, the two components individually reduce ATE from
2.966\,m to 2.619\,m and 2.611\,m, respectively, while their
combination further achieves 2.514\,m. These results show complementary
benefits for driving trajectory estimation.

On ScanNet, the gains are more modest: the full configuration
achieves the lowest ATE of 0.100\,m, while communication alone
yields the lowest Chamfer distance of 0.386. On Mip-NeRF 360,
communication reduces normalized ATE from 0.112 to 0.110, whereas
scale coordination produces no further change at the reported
precision. These results demonstrate that the relative contributions of the two
components vary across scenes and evaluation metrics.

\begin{table}[t]
  \centering
  \caption{\textbf{Component ablation across different camera motions.}
  We evaluate 11 KITTI Odometry sequences, 12 conditions from two
  Virtual KITTI scenes, 10 ScanNet scenes, and 5 Mip-NeRF 360 scenes with a window length of 48 frames.
  Lower values are better; the best value in each column is bolded,
  including ties.}
  \label{tab:component-ablation}
  \fontsize{6.5}{7.2}\selectfont
  \setlength{\tabcolsep}{4pt}
  \renewcommand{\arraystretch}{1.08}

  \resizebox{\linewidth}{!}{%
  \begin{tabular}{c cc c c cc c}
    \toprule[1pt]
    \multirow{2}{*}{Setting}
      & \multirow{2}{*}{Communication}
      & \multirow{2}{*}{Coordination}
      & KITTI Odometry
      & Virtual KITTI
      & \multicolumn{2}{c}{ScanNet}
      & Mip-NeRF 360 \\
    \cmidrule(lr){4-4}
    \cmidrule(lr){5-5}
    \cmidrule(lr){6-7}
    \cmidrule(lr){8-8}
      & & & ATE (m) $\downarrow$
      & ATE (m) $\downarrow$
      & ATE $\downarrow$ & Chamfer $\downarrow$
      & Normalized ATE $\downarrow$ \\
    \midrule
    A & Off & Off
      & 47.086 & 2.966 & 0.103 & 0.388 & 0.112 \\
    B & On  & Off
      & 43.153 & 2.619 & 0.101 & \textbf{0.386}
      & \textbf{0.110} \\
    C & Off & On
      & 19.051 & 2.611 & 0.103 & 0.387 & 0.112 \\
    D & On  & On
      & \textbf{16.874} & \textbf{2.514} & \textbf{0.100} & 0.387
      & \textbf{0.110} \\
    \bottomrule[1pt]
  \end{tabular}%
  }
\end{table}

\begin{figure}[t]
  \centering
  \includegraphics[width=0.8\columnwidth]{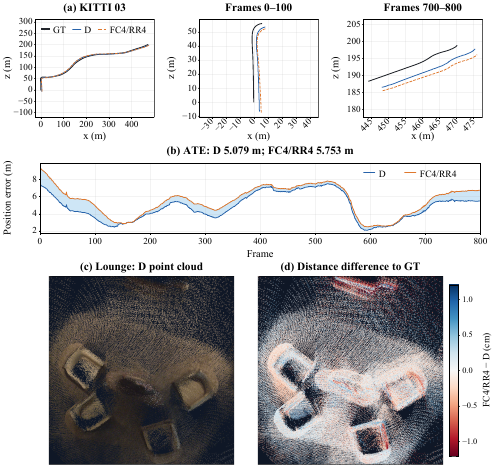}
  \caption{\textbf{Effect of Patch communication on
camera trajectories and local geometry.}
  (a) Ground-truth and independently Sim(3)-aligned estimated
  trajectories on KITTI 03, with two enlarged segments.
  (b) Per-frame position errors.
  (c) Sampled point cloud from D on Lounge.
  (d) Difference in point-to-ground-truth distances (FC4/RR4 minus D, in cm). Blue indicates where D is closer to the reference, while red
  indicates that FC4/RR4 is closer.}
  \label{fig:qualitative-communication}
\end{figure}

\paragraph{Complementing Reference Tokens with Patch Context.} Figure~\ref{fig:qualitative-communication} compares the full
configuration (D) with a reference-token-only baseline on KITTI 03 and the NRGBD Lounge scene. The baseline, denoted FC4/RR4, enables cross-window communication between first-frame Camera tokens and
between 4 first-frame Register tokens,
without the adaptive Patch communication used by D.

On KITTI 03, D produces a trajectory closer to the ground truth in the highlighted segments and reduces ATE from 5.753\,m to 5.079\,m. On Lounge, the point-to-ground-truth distance difference reveals spatially varying changes: D is closer to the reference in some regions of the scene, while FC4/RR4 remains closer in others. These results illustrate how incorporating selected Patch information changes both trajectory estimates and local geometry. Additional ablations are provided in the supplementary material.

\section{Limitations}
VGGT-Confluence improves geometric consistency over long sequences, but its
performance remains influenced by geometric predictions of the frozen backbone, scene structure and availability of informative cross-window views. Although the pipeline achieves competitive efficiency, hierarchical reference reconstruction introduces additional computational overhead.
Future work could explore more efficient cross-window information
selection and scale coordination for complex scenes and camera motions.

\section{Conclusion}
We presented VGGT-Confluence, a training-free framework for consistent long-sequence 3D reconstruction. Guided by frame-level attention sinks, it selectively exchanges geometric context across windows and incorporates complementary Patch information through adaptive head-wise routing. Hierarchical scale coordination further constrains relative window scales over longer temporal spans. Experiments on driving and indoor sequences demonstrate strong tracking and reconstruction performance, achieving the lowest mean ATE on both driving benchmarks and the lowest ATE and Chamfer distance on 1,000-frame ScanNet-50, while maintaining competitive efficiency.

\clearpage
\setcounter{page}{1}
\maketitlesupplementary

\section{Context-Length Scaling of Pose Error and Attention}
\label{sec:supp-long-context-degradation}

Previous studies have reported camera-pose degradation in visual geometry transformers as input sequences grow longer. FastVGGT reports increasing pose errors for VGGT on ScanNet and mitigates long-sequence error accumulation through token merging~\cite{fastvggt_iclr26}. Similarly, Block-Sparse Global Attention observes a decline in the pose-estimation accuracy of VGGT and MapAnything with increasing sequence length on ScanNet~\cite{sparsevggt_cvpr26}. These findings motivate examining how camera errors evolve across individual scenes as the input context expands.

\begin{figure}[h]
  \centering
  \includegraphics[width=\linewidth]{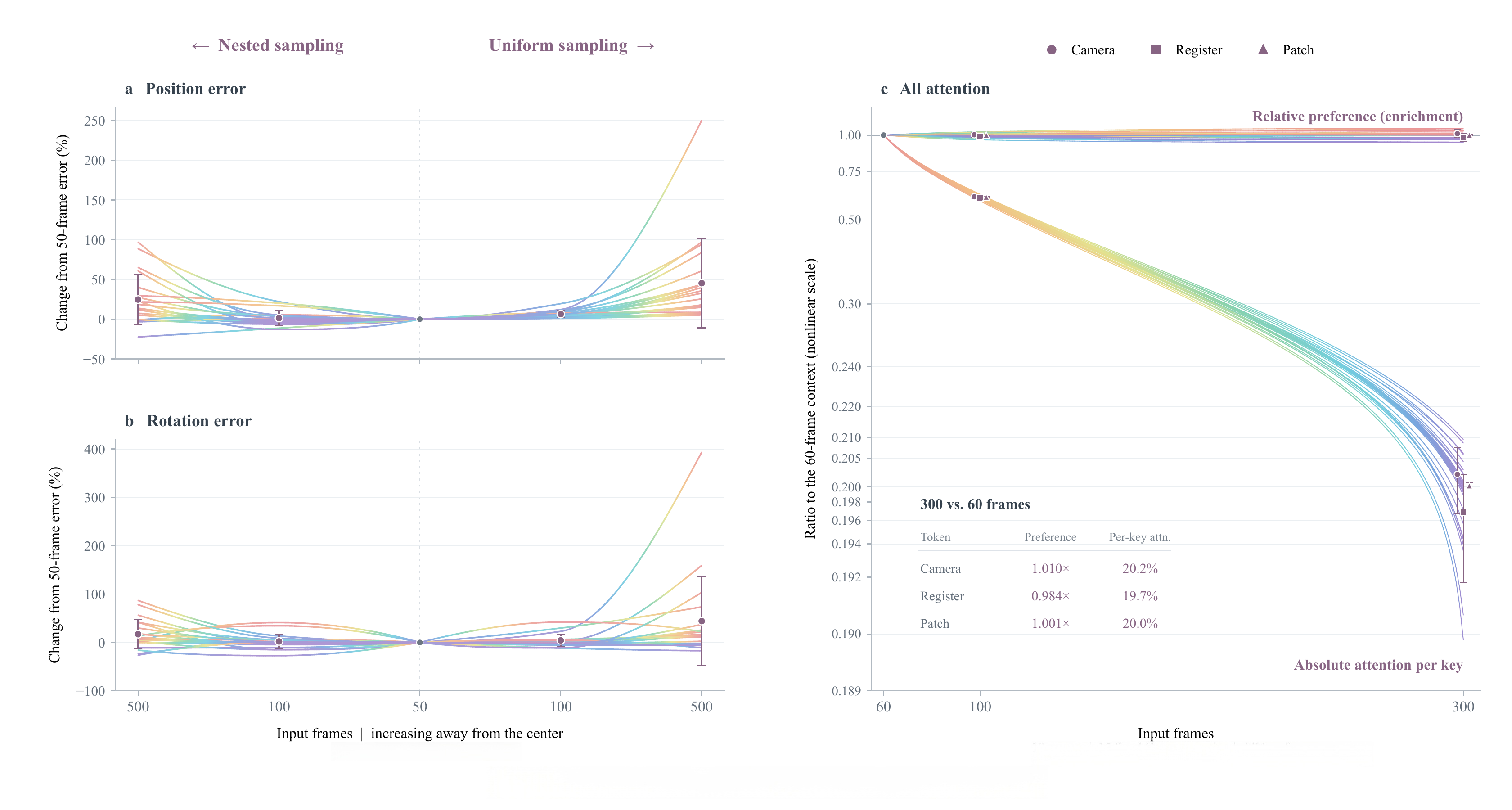}
  \caption{\textbf{Context-length scaling of pose error and attention allocation.} (a,b) Position/rotation error changes across 20 selected ScanNet scenes relative to scene and protocol-specific 50-frame baselines. Nested sampling (left): 30 fixed held-out frames, Sim(3) alignment using 20 disjoint anchors; uniform sampling (right): sequence-level evaluation. (c) Attention from 15 fixed Camera queries to all key frames in a separate 10-scene cohort, averaged over 24 layers.}
  \label{fig:supp-long-context-degradation}
\end{figure}

\begin{figure*}[t]
  \centering
  \includegraphics[width=\textwidth]{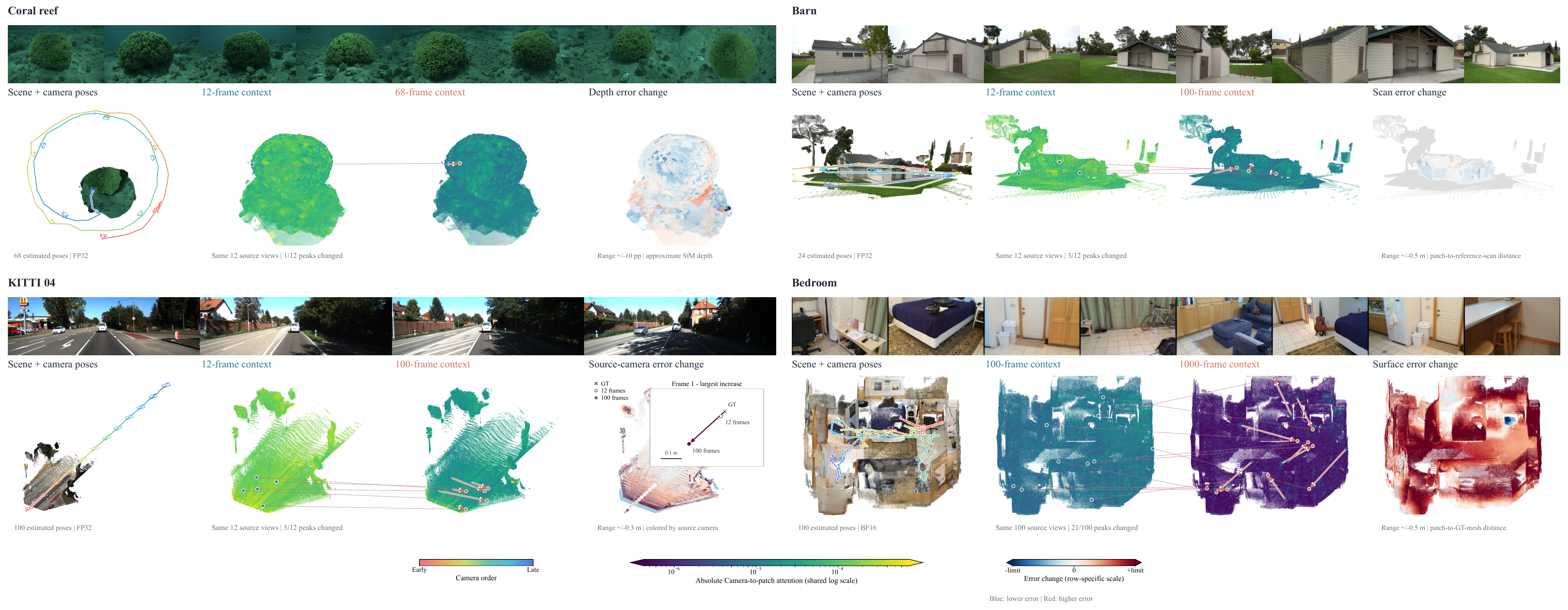}
\caption{\textbf{Context-dependent Camera attention and geometric errors.}
Scenes are arranged in order: Coral reef, Barn, KITTI~04, and Bedroom.
Each group shows input views, reconstructed geometry with camera poses, short- and long-context attention, and the corresponding error change.
Context lengths vary across scenes to provide clear point-cloud visualizations; the same source views are used within each comparison.
Attention is the absolute full-softmax probability from the frame-0 Camera query to Patch keys, averaged over 24 global-attention layers and 16 heads, using a shared logarithmic color scale.
Each scene's error map uses its corresponding geometric reference; blue and red indicate error improvement and worsening, respectively.}
  \label{fig:scannet-context-case}
\end{figure*}

\paragraph{Uniform and nested sampling.}
We evaluate nested and uniform sampling on 20 ScanNet scenes using 50, 100, and 500 input frames. For each scene, sampling protocol, and metric, we report the percentage change relative to its own 50-frame error.

As shown in Figure~\ref{fig:supp-long-context-degradation}(a,b), both sampling protocols exhibit increasing mean relative position and rotation errors as the context grows, with larger increases at 500 frames. Relative to the 50-frame baselines, the scene-averaged increases in position and rotation errors are approximately 45\% and 44\% under uniform sampling, and 25\% and 17\% under nested sampling, respectively. Although the magnitude of change varies across scenes, both protocols show higher average normalized errors with longer contexts. In particular, nested sampling evaluates the same target frames at every context length, demonstrating that this degradation also occurs when the evaluation frames remain fixed.

\paragraph{Attention over all key frames.}
To further understand the long-context pose degradation observed above, we examine how attention allocation changes as the input context grows. Panel (c) uses a separate cohort of ten ScanNet scenes at 60, 100, and 300 frames, with the same 15 fixed non-reference Camera queries throughout. All key frames are included: the query frame, the reference frame, and the remaining frames. We summarize Camera, Register, and Patch keys separately, averaging over 24 global-attention layers and 16 heads.

As the context grows, the number of visible keys also increases. To distinguish changes in average attention allocation from relative preferences for different token types, we consider both mean attention per key and its enrichment relative to uniform allocation. Let $A_{qk}$ denote the attention weight from query $q$ to key $k$, let $N$ be the total number of visible keys, and let $S$ be a specified key group. We define enrichment as
\begin{equation}
  E(S)
  =
  \frac{\operatorname{Mean}_{q}\sum_{k\in S}A_{qk}}{|S|/N}
  =
  N\,a(S),
  \label{eq:supp-enrichment}
\end{equation}
where $a(S)$ is the mean attention per key in $S$. An enrichment of $1$ indicates that the group's average attention per key matches the uniform-allocation baseline, while values above $1$ indicate higher attention per key. In this analysis, $S$ contains all Camera, Register, or Patch keys across the input frames.

To compare context lengths, we normalize both measures to their respective scene- and token-type-specific 60-frame baselines. At 300 frames, mean normalized enrichment is approximately 1.010, 0.984, and 1.001 for Camera, Register, and Patch keys, respectively, remaining close to baseline. Their mean attention per key, however, retains only 20.2\%, 19.7\%, and 20.0\% of the corresponding baseline values. Here, normalized enrichment near $1$ indicates stable relative preference, rather than uniform attention allocation.

This pattern exhibits \emph{attention dilution}: as the number of visible keys increases fivefold, relative preferences for token types change little, while the average attention allocated to each key decreases to approximately one fifth. This behavior is consistent with the relation $E(S)=N\,a(S)$. We hypothesize that this more distributed allocation can weaken the influence of individual geometric cues on camera-pose prediction, providing a possible explanation for the long-context degradation observed above.

To examine how context-dependent changes are distributed in space, Fig.~\ref{fig:scannet-context-case} compares Coral reef, Barn, KITTI~04, and Bedroom. Within each scene, the short- and long-context comparisons use the same source views; context lengths vary to provide clear point-cloud visualizations. The figure maps Camera-to-Patch attention and long-minus-short geometric errors onto each scene. These examples suggest that the effect of a longer context may depend on camera motion and the relationships among views. In Coral reef and Barn, the camera circles the subject and observes it from multiple directions. We hypothesize that these overlapping views provide coordinated geometric cues, helping reduce errors in some regions. KITTI~04 instead follows predominantly one-way motion, where farther views may provide less coordinated cues for the current local geometry; its source-camera residuals increase in the visualization. Bedroom is not a subject-centered orbit and nevertheless shows widespread increases in mesh error, indicating that multi-directional coverage alone does not guarantee improvement. These qualitative comparisons suggest that view coordination may shape the usefulness of longer contexts, but do not establish a causal link between attention redistribution and geometric error.

\section{Attention and Frame Sinks}
\label{sec:supp-routing}

\textit{Attention sinks} describe the concentration of disproportionate attention on a small set of positions; StreamingLLM provides a canonical example~\cite{streamingllm_iclr24}. In multi-frame geometric inference with VGGT, we observe a related concentration associated with the reference frame.

The nearly stable token-type averages in the preceding section conceal a pronounced preference for reference-frame tokens. Using the enrichment defined in Eq.~\ref{eq:supp-enrichment}, we separate keys by frame relation and token type. As shown in Table~\ref{tab:supp-enrichment}, the per-token enrichment of reference-frame Camera keys increases from $47.0\times$ to $131.0\times$ as the context grows from 60 to 300 frames; the corresponding Register enrichment increases from $111.6\times$ to $418.6\times$. We refer to this reference-centered concentration as a \textit{frame sink}, reflecting attention-sink behavior at the frame level.

In windowed reconstruction, the first frame serves as the local geometric reference. Its Camera token participates in camera prediction, while both its Camera and Register tokens exhibit elevated per-token attention enrichment. We therefore hypothesize that these five reference tokens jointly provide a compact representation of the window's geometric context. Our method uses this representation in two ways: exchanging context between reference tokens of the same type across windows, and using reference-query responses to select support windows that supply
complementary Patch information. Individual heads then determine which communication paths to enable based on their relative responses to reference-token and Patch information.

\definecolor{attentionroseone}{RGB}{238,245,251}
\definecolor{attentionrosetwo}{RGB}{214,230,244}
\definecolor{attentionrosethree}{RGB}{180,208,232}
\definecolor{attentionrosefour}{RGB}{133,174,211}
\definecolor{attentionrosefive}{RGB}{76,126,173}
\definecolor{attentionrosesix}{RGB}{40,83,130}

\begin{table}[t]
  \centering
  \caption{Cross-scene\textbf{ unit-token attention enrichment} relative to a uniform-key baseline. Values are mean enrichment over ten ScanNet scans. }
  \label{tab:supp-enrichment}
  \fontsize{6.5}{7.2}\selectfont
  \setlength{\tabcolsep}{1.5pt}
  \renewcommand{\arraystretch}{1.05}
  \newcommand{\attncell}[2]{\cellcolor{#1}#2}
  \newcommand{\attncellwhite}[2]{\cellcolor{#1}\textcolor{white}{#2}}
  \resizebox{\columnwidth}{!}{%
  \begin{tabular}{lrrrrrrrrr}
    \toprule[1pt]
    & \multicolumn{3}{c}{Query frame} & \multicolumn{3}{c}{Reference frame} & \multicolumn{3}{c}{Other frames} \\
    Context & Cam. & Reg. & Patch & Cam. & Reg. & Patch & Cam. & Reg. & Patch \\
    \midrule
    60  & 15.4 & 16.2 & 0.91 & \attncell{attentionroseone}{47.0} & \attncell{attentionrosethree}{111.6} & 2.33 & 15.1 & 15.9 & 0.90 \\
    100 & 15.8 & 16.6 & 0.92 & \attncell{attentionrosetwo}{63.4} & \attncellwhite{attentionrosefive}{164.6} & 2.97 & 15.2 & 15.9 & 0.90 \\
    300 & 17.9 & 18.5 & 0.99 & \attncell{attentionrosefour}{131.0} & \attncellwhite{attentionrosesix}{418.6} & 5.88 & 15.4 & 15.9 & 0.91 \\
    \bottomrule[1pt]
  \end{tabular}}
\end{table}

\section{Layer--Head Attention Heterogeneity}
\label{sec:supp-heterogeneity}

The preceding section motivates treating reference Camera and
Register tokens as a compact representation of window-level
geometric context. Further analysis reveals that attention to
cross-frame information also varies substantially across layers
and heads.

Figure~\ref{fig:supp-head-heatmap} shows the attention mass assigned
by non-reference Camera queries to Register keys in other frames
under a 300-frame context. Each cell corresponds to one
global-attention layer and one head, reporting the percentage
averaged equally over ten ScanNet scenes. These differences indicate
that attention channels assign varying importance to cross-frame
Register information. This observation motivates selecting cross-window information
individually for each head. After selecting Patch support windows,
we use the responses of the current window's reference Camera and
Register queries to independently enable reference-token and Patch
communication at each global-attention layer. Each head can thus
retain local attention only, receive either type of remote
information, or receive both.

\newsavebox{\suppheatmapbox}
\begin{lrbox}{\suppheatmapbox}
\begin{minipage}{\textwidth}
    \centering
    \includegraphics[width=\textwidth]
    {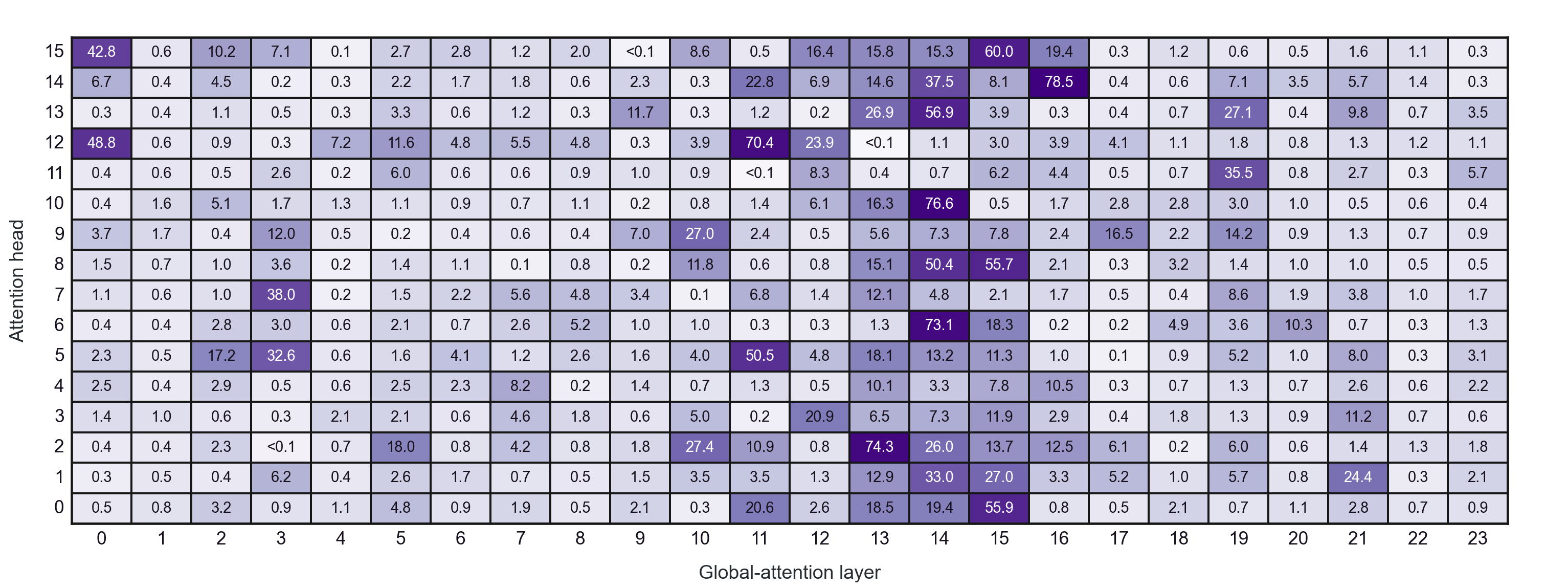}
    \captionof{figure}{\textbf{Camera-query-to-other-frame-Register attention mass across layers and heads.}
    Each cell reports the equal-scene mean full-softmax
    attention mass assigned to Register keys in other
    frames by the shared non-reference Camera-query
    cohort at 300 frames, for one of the 24
    global-attention layers and 16 heads.
    Darker cells indicate larger cross-frame Register
    mass; cell labels show the actual percentages.}
    \label{fig:supp-head-heatmap}
\end{minipage}
\end{lrbox}

\section{Additional Results}
\label{sec:supp-results}

\paragraph{Dense reconstruction}
\label{sec:supp-rgbd-results}

We further evaluate dense reconstruction on 7-Scenes and NRGBD at two input-frame strides. Table~\ref{tab:rgbd} reports Accuracy (Acc), Completeness (Comp), and Normal Consistency (NC), which measure surface accuracy, completeness, and normal agreement, respectively. On 7-Scenes, our method improves surface completeness and normal consistency at both strides. With W64 and stride 3, Comp decreases from 0.030 for VGGT-Long to 0.023. At stride 10, Comp likewise decreases from 0.030 to 0.023, and NC increases from 0.654 to 0.667. On NRGBD, Ours-W64 improves over both VGGT-Long and VGGT-SLAM in Acc, Comp, and NC at stride 3. At stride 10, it also achieves lower Acc and higher NC than both methods, while its Comp falls between them. The improvements on 7-Scenes indicate that longer-range geometric context helps recover more complete and consistent indoor surfaces. The NRGBD results further demonstrate that these benefits extend beyond a single indoor benchmark, although the relative gains depend on the input sampling interval and reconstruction metric. In particular, the different trends in completeness at stride 10 suggest that increasing temporal context does not uniformly improve all aspects of reconstruction, highlighting the importance of balancing cross-window information and local geometric details.

\newsavebox{\supprgbdbox}
\begin{lrbox}{\supprgbdbox}
\begin{minipage}{\textwidth}
  \centering
  \captionof{table}{\textbf{Quantitative results on 7-Scenes and NRGBD.} Acc and Comp are
  lower-is-better; NC is higher-is-better. Mean/Med. aggregate per-sequence
  metrics; each Ours configuration covers all 18 sequences on 7-Scenes
  and all nine scenes on NRGBD. NC averages the two directional
  normal-consistency scores. Purple shading ranks displayed metrics of
  VGGT-SLAM, VGGT-Long, and Ours within each dataset and stride; darker
  is better, and tied values share the same shade. $\dagger$ includes partially supported
  scale hierarchies in 10 of the 54 NRGBD runs. \textit{OOM} denotes
  out-of-memory.}
  \label{tab:rgbd}

  \fontsize{6.2}{7.1}\selectfont
  \setlength{\tabcolsep}{8pt}
  \renewcommand{\arraystretch}{1.04}

  \definecolor{rgbdpurple2}{RGB}{249,247,252}
  \definecolor{rgbdpurple3}{RGB}{241,235,248}
  \definecolor{rgbdpurple4}{RGB}{228,217,240}
  \definecolor{rgbdpurple5}{RGB}{211,192,229}
  \definecolor{rgbdpurple6}{RGB}{190,163,214}
  \newcommand{\rgbdcell}[2]{\cellcolor{rgbdpurple#1}#2}

  \resizebox{\textwidth}{!}{%
  \begin{tabular}{
    @{}>{\hspace{0.12em}}l<{\hspace{0.12em}}|*{6}{c}|*{6}{c}
  }
    \toprule[1pt]
    \multirow{3}{*}{Method}
      & \multicolumn{6}{c|}{\textbf{Stride 3}}
      & \multicolumn{6}{c}{\textbf{Stride 10}} \\
    \cmidrule(lr){2-7} \cmidrule(lr){8-13}
      & \multicolumn{2}{c}{Acc $\downarrow$}
      & \multicolumn{2}{c}{Comp $\downarrow$}
      & \multicolumn{2}{c|}{NC $\uparrow$}
      & \multicolumn{2}{c}{Acc $\downarrow$}
      & \multicolumn{2}{c}{Comp $\downarrow$}
      & \multicolumn{2}{c}{NC $\uparrow$} \\
    \cmidrule(lr){2-3} \cmidrule(lr){4-5} \cmidrule(lr){6-7}
    \cmidrule(lr){8-9} \cmidrule(lr){10-11} \cmidrule(lr){12-13}
      & Mean & Med. & Mean & Med. & Mean & Med.
      & Mean & Med. & Mean & Med. & Mean & Med. \\
    \midrule

    \multicolumn{13}{c}{\textbf{7-Scenes}} \\
    \midrule

    CUT3R & 0.164 & 0.113 & 0.055 & 0.018 & 0.558 & 0.585 & 0.048 & 0.023 & 0.025 & 0.009 & 0.612 & 0.676 \\

    Fast3R & 0.058 & 0.024 & 0.048 & 0.009 & 0.600 & 0.654 & 0.041 & 0.017 & 0.051 & 0.012 & 0.634 & 0.709 \\

    VGGT
      & \textit{OOM} & \textit{OOM} & \textit{OOM}
      & \textit{OOM} & \textit{OOM} & \textit{OOM}
      & 0.019 & 0.019 & 0.031 & 0.024 & 0.632 & 0.633 \\

    VGGT$^{*}$
      & 0.016 & 0.018 & 0.027 & 0.024 & 0.621 & 0.621
      & 0.019 & 0.019 & 0.031 & 0.024 & 0.632 & 0.632 \\

    VGGT-Omega
      & 0.017 & 0.016 & 0.016 & 0.017 & 0.614 & 0.615
      & 0.018 & 0.017 & 0.017 & 0.017 & 0.631 & 0.617 \\

    VGGT-SLAM
      & \rgbdcell{2}{0.040} & \rgbdcell{2}{0.031}
      & \rgbdcell{2}{0.040} & \rgbdcell{2}{0.034}
      & \rgbdcell{2}{0.625} & \rgbdcell{2}{0.628}
      & \rgbdcell{2}{0.043} & \rgbdcell{2}{0.030}
      & \rgbdcell{2}{0.046} & \rgbdcell{2}{0.040}
      & \rgbdcell{2}{0.633} & \rgbdcell{2}{0.632} \\

    VGGT-Long
      & \rgbdcell{6}{0.022} & \rgbdcell{6}{0.019}
      & \rgbdcell{4}{0.030} & \rgbdcell{3}{0.023}
      & \rgbdcell{3}{0.635} & \rgbdcell{3}{0.636}
      & \rgbdcell{6}{0.019} & \rgbdcell{6}{0.018}
      & \rgbdcell{3}{0.030} & \rgbdcell{3}{0.023}
      & \rgbdcell{3}{0.654} & \rgbdcell{3}{0.650} \\

    \midrule

    \textbf{Ours-W24}
      & \rgbdcell{3}{0.026} & \rgbdcell{3}{0.024}
      & \rgbdcell{6}{0.023} & \rgbdcell{6}{0.017}
      & \rgbdcell{4}{0.644} & \rgbdcell{5}{0.646}
      & \rgbdcell{3}{0.024} & \rgbdcell{3}{0.022}
      & \rgbdcell{5}{0.024} & \rgbdcell{5}{0.019}
      & \rgbdcell{4}{0.660} & \rgbdcell{6}{0.664} \\

    \textbf{Ours-W48}
      & \rgbdcell{4}{0.025} & \rgbdcell{3}{0.024}
      & \rgbdcell{6}{0.023} & \rgbdcell{6}{0.017}
      & \rgbdcell{5}{0.648} & \rgbdcell{5}{0.646}
      & \rgbdcell{5}{0.023} & \rgbdcell{5}{0.021}
      & \rgbdcell{6}{0.023} & \rgbdcell{6}{0.018}
      & \rgbdcell{5}{0.663} & \rgbdcell{5}{0.662} \\

    \textbf{Ours-W64}
      & \rgbdcell{5}{0.024} & \rgbdcell{5}{0.023}
      & \rgbdcell{6}{0.023} & \rgbdcell{5}{0.018}
      & \rgbdcell{6}{0.649} & \rgbdcell{6}{0.655}
      & \rgbdcell{5}{0.023} & \rgbdcell{5}{0.021}
      & \rgbdcell{6}{0.023} & \rgbdcell{6}{0.018}
      & \rgbdcell{6}{0.667} & \rgbdcell{6}{0.664} \\

    \midrule
    \multicolumn{13}{c}{\textbf{NRGBD}} \\
    \midrule

    CUT3R & 0.306 & 0.217 & 0.114 & 0.051 & 0.586 & 0.633 & 0.143 & 0.073 & 0.048 & 0.016 & 0.669 & 0.785 \\

    Fast3R & 0.072 & 0.035 & 0.025 & 0.009 & 0.666 & 0.759 & 0.055 & 0.026 & 0.027 & 0.010 & 0.735 & 0.858 \\

    VGGT
      & \textit{OOM} & \textit{OOM} & \textit{OOM}
      & \textit{OOM} & \textit{OOM} & \textit{OOM}
      & 0.014 & 0.014 & 0.015 & 0.009 & 0.874 & 0.871 \\

    VGGT$^{*}$
      & 0.029 & 0.017 & 0.017 & 0.011 & 0.830 & 0.838
      & 0.014 & 0.014 & 0.015 & 0.009 & 0.874 & 0.871 \\

    VGGT-Omega
      & 0.012 & 0.012 & 0.007 & 0.007 & 0.883 & 0.883
      & 0.012 & 0.013 & 0.007 & 0.007 & 0.898 & 0.904 \\

    VGGT-SLAM
      & \rgbdcell{2}{0.023} & \rgbdcell{4}{0.021}
      & \rgbdcell{2}{0.019} & \rgbdcell{5}{0.011}
      & \rgbdcell{3}{0.834} & \rgbdcell{4}{0.833}
      & \rgbdcell{5}{0.016} & \rgbdcell{4}{0.016}
      & \rgbdcell{6}{0.013} & \rgbdcell{2}{0.011}
      & \rgbdcell{4}{0.866} & \rgbdcell{6}{0.867} \\

    VGGT-Long
      & \rgbdcell{5}{0.021} & \rgbdcell{4}{0.021}
      & \rgbdcell{2}{0.019} & \rgbdcell{3}{0.012}
      & \rgbdcell{4}{0.841} & \rgbdcell{2}{0.829}
      & \rgbdcell{2}{0.023} & \rgbdcell{5}{0.015}
      & \rgbdcell{2}{0.020} & \rgbdcell{2}{0.011}
      & \rgbdcell{5}{0.869} & \rgbdcell{5}{0.852} \\

    \midrule

    \textbf{Ours-W24}$^{\dagger}$
      & \rgbdcell{5}{0.021} & \rgbdcell{2}{0.022}
      & \rgbdcell{6}{0.017} & \rgbdcell{5}{0.011}
      & \rgbdcell{2}{0.829} & \rgbdcell{3}{0.830}
      & \rgbdcell{3}{0.019} & \rgbdcell{2}{0.020}
      & \rgbdcell{3}{0.018} & \rgbdcell{4}{0.010}
      & \rgbdcell{2}{0.847} & \rgbdcell{2}{0.846} \\

    \textbf{Ours-W48}$^{\dagger}$
      & \rgbdcell{3}{0.022} & \rgbdcell{2}{0.022}
      & \rgbdcell{2}{0.019} & \rgbdcell{2}{0.013}
      & \rgbdcell{5}{0.843} & \rgbdcell{5}{0.836}
      & \rgbdcell{3}{0.019} & \rgbdcell{3}{0.017}
      & \rgbdcell{4}{0.016} & \rgbdcell{4}{0.010}
      & \rgbdcell{3}{0.849} & \rgbdcell{3}{0.849} \\

    \textbf{Ours-W64}$^{\dagger}$
      & \rgbdcell{6}{0.020} & \rgbdcell{6}{0.020}
      & \rgbdcell{4}{0.018} & \rgbdcell{6}{0.010}
      & \rgbdcell{6}{0.847} & \rgbdcell{6}{0.838}
      & \rgbdcell{6}{0.015} & \rgbdcell{6}{0.013}
      & \rgbdcell{5}{0.015} & \rgbdcell{6}{0.009}
      & \rgbdcell{6}{0.874} & \rgbdcell{6}{0.867} \\

    \bottomrule[1pt]
  \end{tabular}%
  }
\end{minipage}
\end{lrbox}

\begin{figure}[H]
    \centering
    \includegraphics[width=\linewidth]{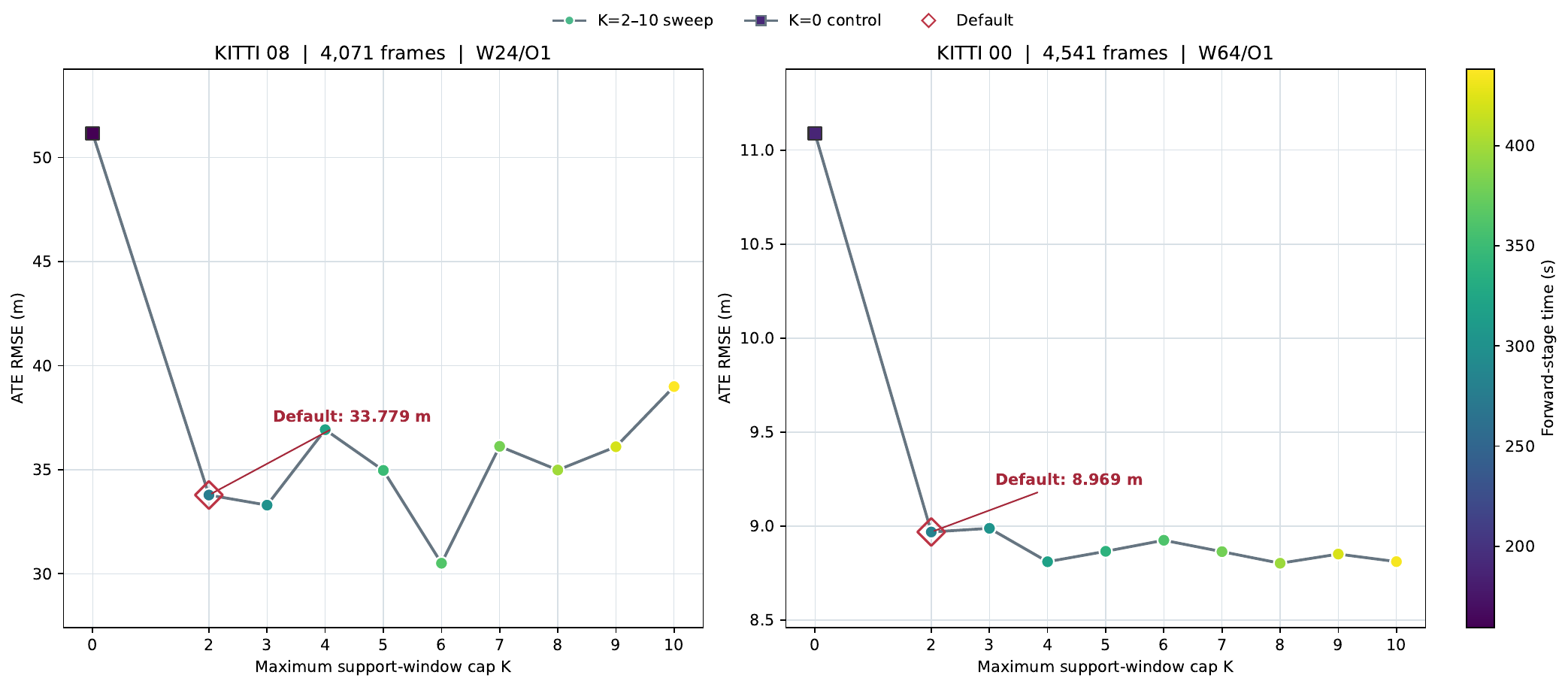}
    \caption{\textbf{Effect of the Patch support-window cap (K) on KITTI 08 and KITTI 00.} The vertical axis shows ATE RMSE in meters after sequence-level
Sim(3) alignment, and point color indicates forward-stage time in seconds. $K=0$ is the no-communication control.}
    \label{fig:k-sweep-ate-time}
\end{figure}

\paragraph{Number of support windows.}
Fig.~\ref{fig:k-sweep-ate-time} shows the effect of the maximum
number of remote support windows, $K$, on trajectory accuracy and forward-stage time.  The sweep indicates that enabling remote support reduces ATE relative to the no-communication control on both sequences. Within the sweep, the lowest ATE occurs at $K=6$ for KITTI 08 and $K=8$ for KITTI 00, while forward-stage time generally increases with $K$ and accuracy does not improve monotonically. We use $K=2$ as the default to balance accuracy and computational cost.

\paragraph{Number of levels.}
We vary the hierarchical scale coordination (HSC) depth on all 11 KITTI Odometry
sequences with $W=48$ and the default cross-window
communication enabled. As shown in
Table~\ref{tab:hsc-level-ablation}, one level reduces mean ATE from
43.153\,m to 18.772\,m, while three levels further reduce it to
16.874\,m. Additional levels provide diminishing returns: six levels
achieve 16.834\,m, an improvement of only 0.040\,m over three levels.
Since deeper hierarchies require additional reference contexts, we
use three levels as a practical balance between accuracy
and complexity.

\begin{table}[H]
  \centering
  \caption{\textbf{Effect of HSC hierarchy depth.}
  Blue highlights our selected configuration;
  the best result is bolded.}
  \label{tab:hsc-level-ablation}

  \fontsize{8.5pt}{10pt}\selectfont
  \renewcommand{\arraystretch}{1.05}
  \setlength{\tabcolsep}{3pt}
  \setlength{\aboverulesep}{2pt}
  \setlength{\belowrulesep}{2pt}

  \begin{tabular*}{\columnwidth}
    {@{\extracolsep{\fill}}ccc@{}}
    \toprule
    \multicolumn{3}{c}{
      \rule[-3pt]{0pt}{12pt}
      HSC levels: Mean ATE (m) $\downarrow$
    } \\
    \midrule
    \rule[-3pt]{0pt}{12pt}
    L1: 18.772
      & L1--L2: 17.743
      & \cellcolor{blue!12} L1--L3: 16.874 \\
    \rule[-3pt]{0pt}{12pt}
    L1--L4: 16.835
      & L1--L5: 16.835
      & L1--L6: \textbf{16.834} \\
    \bottomrule
  \end{tabular*}
\end{table}

\onecolumn

\noindent\usebox{\suppheatmapbox}\par
\vspace{10pt}
\noindent\usebox{\supprgbdbox}\par

\newpage

\begingroup
\centering

\includegraphics[width=\linewidth]
{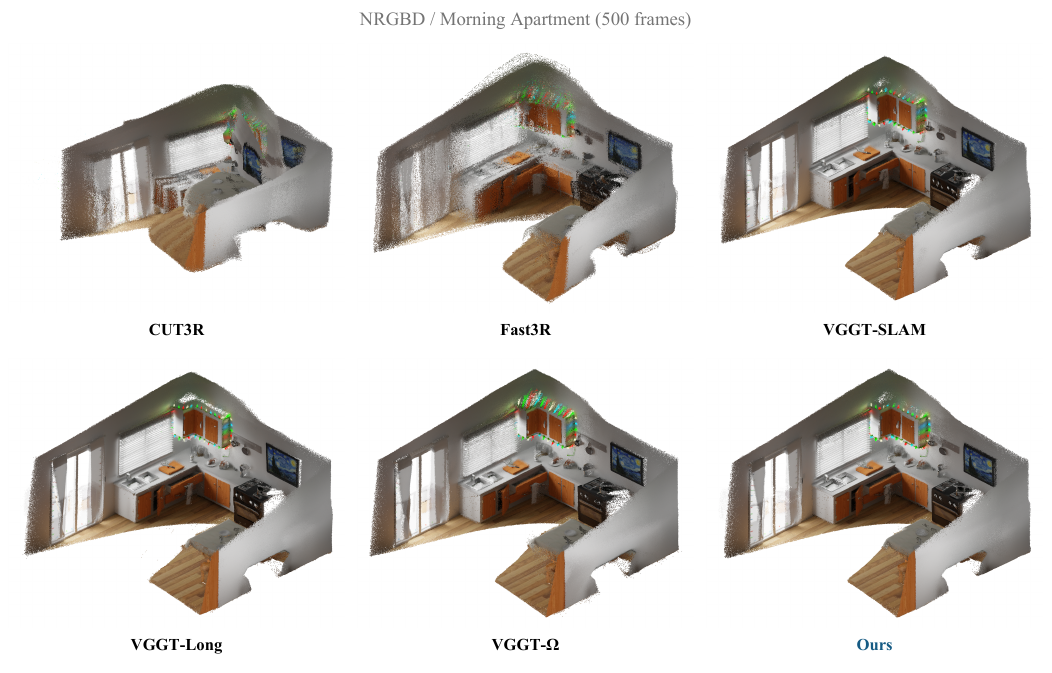}
\par

\captionof{figure}{\textbf{Indoor scene reconstruction on NRGBD
Morning Apartment.}
VGGT-Confluence recovers a coherent arrangement of
windows, cabinets, and countertops.
The colored lights above the wall cabinet remain
spatially concentrated, whereas VGGT-$\Omega$ exhibits
multiple displaced colored contours in the same region.}
\label{fig:qual_apartment}

\vspace{6pt}

\includegraphics[width=\linewidth]
{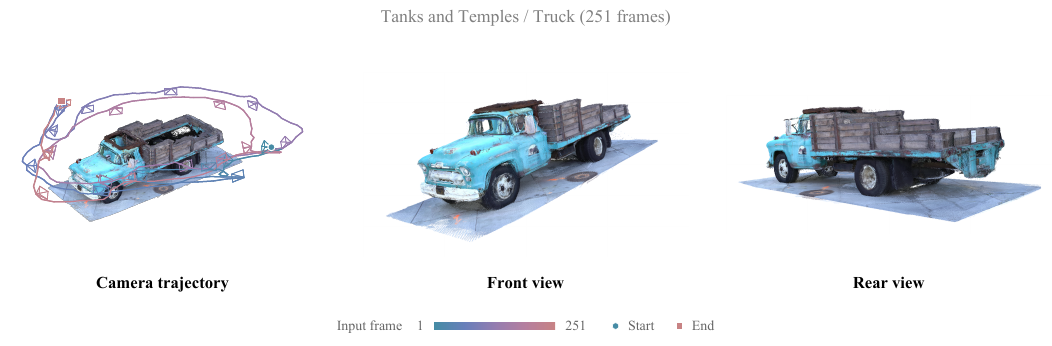}
\par

\captionof{figure}{\textbf{Reconstruction under subject-centered camera motion.}
VGGT-Confluence reconstructs the Truck scene
from Tanks and Temples
(\href{https://doi.org/10.1145/3072959.3073599}
{Knapitsch et al., ACM TOG, 2017})
using 251 input frames.
Left: reference SfM camera trajectory colored by
frame index. Middle and right: front and rear views
of the same reconstruction.}
\label{fig:truck_reconstruction}

\par
\endgroup

\newpage

\begingroup
\centering

\includegraphics[width=\linewidth]
{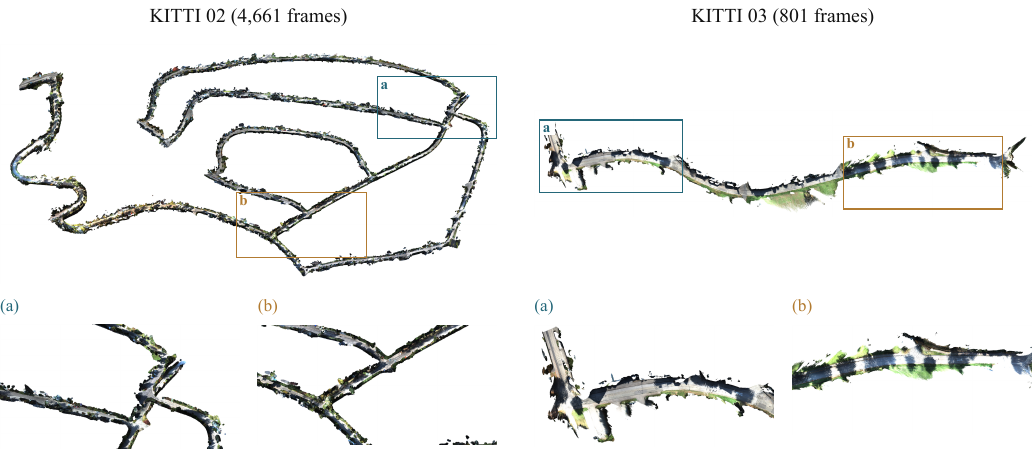}
\par

\captionof{figure}{\textbf{Long-sequence driving reconstructions
on KITTI 02 and KITTI 03.}
VGGT-Confluence reconstructs the road layouts over 4,661 and 801 input frames, respectively. Insets (a) and (b) enlarge the marked road sections and turns in each scene. All views are rendered from the same globally registered point cloud for each sequence, and the insets use no additional local alignment.}
\label{fig:qual_kitti02_03_map}

\par
\vspace{6pt}

\includegraphics[width=\linewidth]
{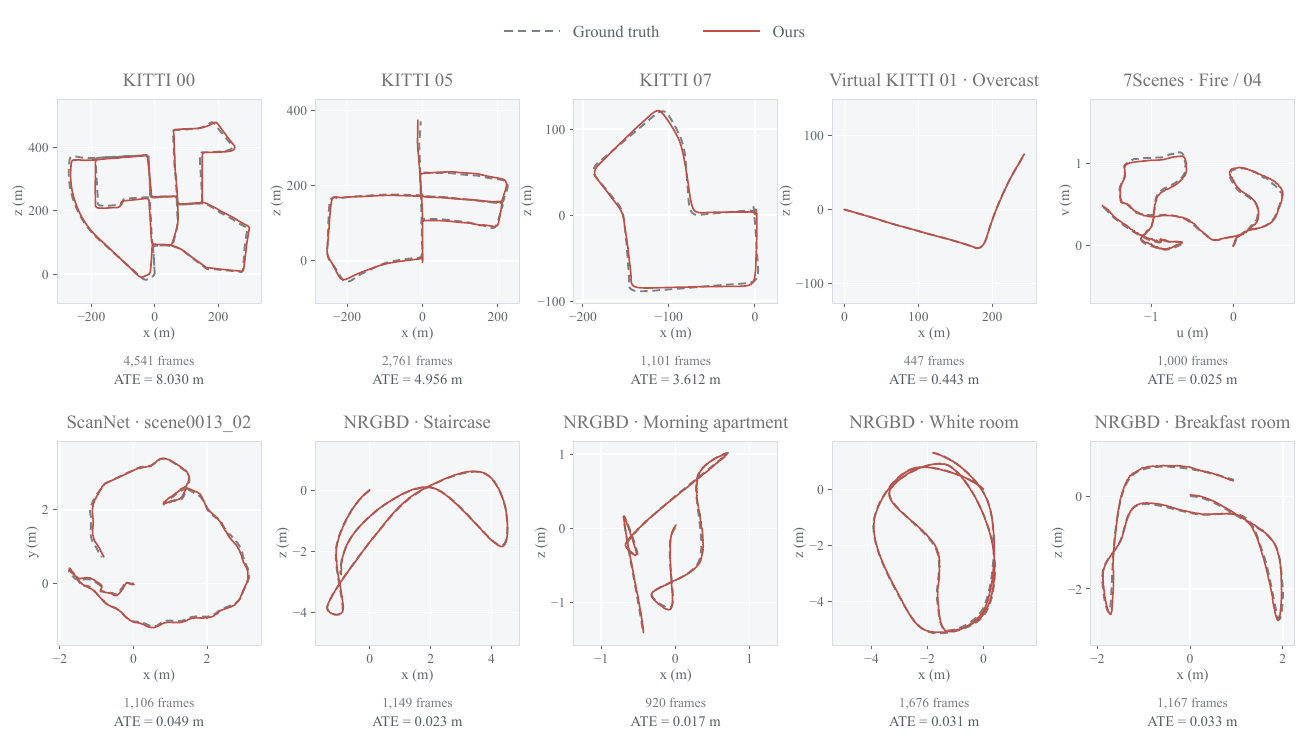}
\par

\captionof{figure}{\textbf{Camera trajectories on ten
indoor and outdoor sequences across five datasets.}
Projected trajectories from VGGT-Confluence (solid red)
are compared with ground truth (dashed lines).
The examples cover driving routes with loops, paths
with separated endpoints, and indoor trajectories
with repeated turns.
Each panel reports the input frame count and ATE
in meters.}
\label{fig:qual_trajectories}

\par
\endgroup

\end{document}